\documentclass[10pt,twocolumn,letterpaper]{article}

\usepackage[pagenumbers]{cvpr}      %

\usepackage{stfloats}
\usepackage{cuted} %

\usepackage{currfile} %

\usepackage{caption} %

\usepackage{microtype}

\usepackage{bm}
\usepackage[breakable,skins,most]{tcolorbox}
\usepackage{calc}
\usepackage{multirow}
\usepackage{pifont}
\usepackage{colortbl}
\usepackage[T1,OT1]{fontenc}  %
\usepackage{tikz}
\usepackage{pdfrender}
\usepackage{nicematrix}
\usepackage{relsize}
\usepackage{xparse}
\usepackage{titletoc}
\usepackage{amsthm}  %
\usepackage{algorithm}
\usepackage{algpseudocode}
\usepackage{fvextra}
\DeclareUnicodeCharacter{2192}{\ensuremath{\rightarrow}}

\usetikzlibrary{patterns,arrows.meta}

\newtheorem{theorem}{Theorem}
\newtheorem{proposition}{Proposition}

\theoremstyle{definition}
\newtheorem{definition}{Definition}

\definecolor{goodgreen}{rgb}{0.0, 0.56, 0.0}
\definecolor{badgray}{HTML}{666666}
\definecolor{oursrow}{rgb}{0.98, 0.94, 1.0}
\definecolor{ourpurple}{RGB}{225, 213, 231}
\definecolor{black}{rgb}{0,0,0}
\definecolor{conceptA}{RGB}{241, 84, 35}
\definecolor{conceptB}{RGB}{2, 129, 162}
\colorlet{conceptAdark}{conceptA!50!black!50}
\colorlet{conceptBdark}{conceptB!50!black!50}

\definecolor{lineopcolor}{RGB}{31, 119, 180}
\definecolor{planeopcolor}{RGB}{214, 39, 40}

\newcommand{\method}{\textup{\textsc{ELPO}}\xspace}
\newcommand{\methodfull}{\textbf{E}lementary \textbf{L}ine and \textbf{P}lane \textbf{O}perations\xspace}

\newcommand{\LineOpFull}{Elementary Line Operation\xspace}
\newcommand{\PlaneOpFull}{Elementary Oriented-Plane Operation\xspace}

\newcommand{\supref}[1]{Supp.~\ref{#1}}

\newcommand{\matr}[1]{\bm{#1}}          %
\newcommand{\vect}[1]{\bm{#1}}          %

\newcommand{\WQ}{\matr{W}_{Q}}          %
\newcommand{\WK}{\matr{W}_{K}}          %
\newcommand{\WQK}{\matr{W}_{QK}}        %
\newcommand{\Ssym}{\matr{S}}            %
\newcommand{\Askew}{\matr{A}}           %
\newcommand{\lineL}{\mathcal{L}}        %
\newcommand{\planeP}{\mathcal{P}}       %
\newcommand{\proj}{\matr{P}}            %
\newcommand{\phiL}{\phi_{\lineL}}       %
\newcommand{\phiP}{\phi_{\planeP}}      %

\DeclareMathOperator{\rank}{rank}

\newcommand{\nummodels}{14\xspace}     %

\newlength{\DepthReference}
\newlength{\HeightReference}
\newlength{\Width}%

\newcommand{\MyColorBox}[2][red]%
{%
    \settowidth{\Width}{#2}%
    \fcolorbox{#1}{white}%
    {%
        \raisebox{-\DepthReference}%
        {%
                \parbox[b][\HeightReference+\DepthReference][c]{\Width}{\centering\textcolor{#1}{#2}}%
        }%
    }%
}

\definecolor{cvprblue}{rgb}{0.21,0.49,0.74}
\usepackage[pagebackref,breaklinks,colorlinks,allcolors=cvprblue,hypertexnames=false]{hyperref}

\def\confName{CVPR}
\def\confYear{2027}

\title{The Relational Geometry of Attention}

\author{%
Federico Chinello\textsuperscript{1}\quad
Francesco Gentile\textsuperscript{1,2}\quad
Lorenzo Vaquero\textsuperscript{2}\quad
Elisa Ricci\textsuperscript{1,2}\\
\textsuperscript{1}University of Trento\qquad
\textsuperscript{2}Fondazione Bruno Kessler\\[0.4em]
{\small\href{https://federicochinello.com/ELPO}{\textbf{\texttt{federicochinello.com/ELPO}}}}
}

\begin{document}
\maketitle

\begin{abstract}
Vision transformers use attention to determine which image regions interact, yet the relations governing these interactions remain poorly understood.
Existing weight-based analyses primarily decompose query-key (QK) weight matrices into singular modes.
However, while visual relations such as ``same shape'' or ``left of'' behave predictably when two objects exchange roles, the scores of individual singular modes generally do not follow a fixed rule when two tokens exchange query and key roles.
We introduce \method (\methodfull), a training-free, data-free framework that exactly decomposes each QK weight matrix into elementary operations. Each operation computes an interaction score between two tokens through their projections onto a shared line or oriented plane.
Swapping two tokens leaves line-operation scores unchanged and flips the sign of plane-operation scores.
\method thus separates symmetric and directional interactions by construction, while exactly preserving the original attention computation.
Across \nummodels frozen vision backbones, we demonstrate that the scores of individual elementary operations can predict relations between objects without training a classifier, outperforming singular modes, especially for directional relations.
We further show that operations can be associated with natural-language concepts, yielding more coherent attention-head topics than singular modes, and that their subspaces enable parameter-efficient adaptation.
\end{abstract}

\begin{figure}[!t]
\centering
\includegraphics[width=\columnwidth]{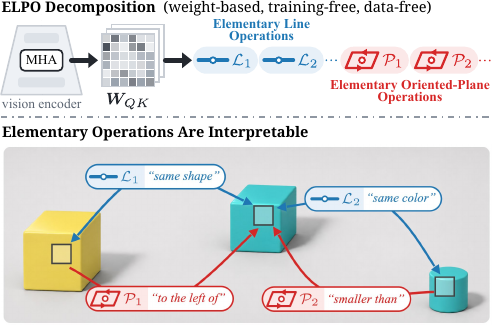}
\caption{%
	\textbf{\method makes explicit elementary computations encoded in pretrained weights.}
	\textbf{(top)} For each attention head of a vision encoder, \method exactly decomposes the query--key weight matrix $\WQK$ into \textcolor{lineopcolor}{elementary line operations} $\mathcal{L}_i$ and \textcolor{planeopcolor}{elementary oriented-plane operations} $\mathcal{P}_j$, using only the weights.
	\textbf{(bottom)} Exchanging two image tokens preserves a line operation's score and reverses a plane operation's score.
	These fixed exchange rules match the behavior of symmetric relations, such as ``\emph{same shape}'', and directional relations, such as ``\emph{to the left of}'', respectively.
	We empirically show that individual operation scores predict such relations in completely frozen vision backbones (\cref{sec:experiments:clevr}).
	We also show that textual concepts can be attributed to operations (\cref{sec:experiments:concepts}).
}
\label{fig:teaser}
\end{figure}

\section{Introduction}
\label{sec:intro}

Vision transformers underpin modern vision encoders across supervised~\cite{dosovitskiy2021image}, self-supervised~\cite{oquab2024dinov2}, and language-supervised~\cite{radford2021learning} learning paradigms.
Mechanistic interpretability aims to explain the computations underlying their representations~\cite{sharkey2025open}.
However, most research on vision transformers has largely focused on \emph{what} individual components represent~\cite{gandelsman2024interpreting,balasubramanian2024decomposing,gentile2026weights}, leaving a fundamental question comparatively unexplored: \emph{how does attention determine which parts of an image interact?}

Most approaches to interpreting attention rely on \emph{activations}: attention and relevance maps~\cite{chefer2021transformer}, probes and interventions on token features~\cite{lepori2024beyond,li2025does}, or head outputs aligned with text~\cite{gandelsman2024interpreting,balasubramanian2024decomposing}.
Their interpretations therefore strongly depend on the images used to compute these activations.
In contrast, \emph{weight-based} approaches analyze model parameters directly~\cite{elhage2021mathematical,gentile2026weights}.
Within attention, the query--key (QK) weight matrix $\WQK$ is of particular interest as it defines the bilinear operator that governs interactions between tokens. %
In vision transformers, it has so far been decomposed mainly
via singular value decomposition (SVD)~\cite{pan2024dissecting,doshi2026bi}.

SVD decomposes the QK weight matrix into a sum of rank-one singular modes. Each mode scores a token pair by multiplying the scalar projections of the query and key onto two different directions.
\citet{pan2024dissecting} use the angle between these directions to assess whether
attention favors similar or dissimilar tokens, while \citet{doshi2026bi} attribute modes
to content, position, or both using activations from thousands of images.
However, because the two SVD directions generally differ, the relational meaning of each mode must be established individually.
Moreover, while visual relations such as ``\emph{same shape}'' and ``\emph{left of}'' behave predictably when objects exchange roles (\eg, ``\emph{left of}'' becomes ``\emph{right of}''), individual singular modes generally lack this property: the score for one token order does not determine the score when two tokens swap query and key roles.
This makes singular modes hard to interpret as units
encoding visual relations between image regions, a limitation especially relevant for
spatial relations, which remain challenging even for large vision--language
models~\cite{yuksekgonul2023when,kamath2023whats}.

To this end, we introduce \textbf{\method} (\methodfull), a framework that decomposes the
QK weight matrix into two types of elementary operations (\cref{fig:teaser}):
\emph{line operations}, which multiply query and key's scalar projections onto a shared line,
and \emph{oriented-plane operations}, which compute the signed area spanned by their
projections onto a shared oriented plane. Together, they \emph{exactly} reproduce the QK weight matrix without
changing model outputs.  Unlike singular modes, each operation compares
query and key within a single shared subspace and is symmetric or skew-symmetric by
construction: exchanging tokens leaves line scores unchanged and flips the sign of
plane scores. As a result, line operations model the part of attention shared by
both token orders, while plane operations account for the part that reverses, cleanly
separating symmetric from directional interactions. \method is \emph{training-free} and \emph{data-free}: since the operations
depend only on the weights, they reflect the model itself rather than the images used to
probe it, and data serve only to interpret them afterwards.

We evaluate \method on \nummodels vision transformers spanning supervised
(ViT~\cite{dosovitskiy2021image}), self-supervised (MAE~\cite{he2022masked},
I-JEPA~\cite{assran2023self}, DINOv2~\cite{oquab2024dinov2}), and language-supervised
(CLIP~\cite{radford2021learning}, SigLIP~2~\cite{tschannen2025siglip}) learning.
Our experiments on the CLEVR~\cite{johnson2017clevr} dataset show that the sign of a single elementary operation extracted from pretrained weights directly predicts relations between objects, without fine-tuning or training an additional classifier. Plane operations capture
directional relations and line operations capture symmetric ones, both outperforming
singular modes. We further use captioned images to describe individual operations and entire attention heads in natural language, yielding more coherent head topics than SVD, even in models trained without language supervision. Finally, we use the operation subspaces to learn parameter-efficient edits that adapt pretrained models to new tasks. On three classification benchmarks, these edits match LoRA~\cite{hu2022lora} at the same parameter budget and outperform SVD-based SVFT~\cite{lingam2024svft}.

Our main \textbf{contributions} are:
(i)~\emph{\method}: a training-free, data-free framework that exactly decomposes the QK
weight matrix into elementary line and oriented-plane operations with guaranteed symmetric and skew-symmetric exchange behavior;
(ii)~\textit{visual relation prediction}: we show that the sign of a single elementary operation can predict object relations on CLEVR across \nummodels frozen vision backbones, more accurately than SVD modes and without learning a classifier;
(iii)~\textit{interpretation and adaptation}: operations yield more coherent attention-head topics than
SVD and enable parameter-efficient adaptation competitive with LoRA.

\section{Related Work}
\label{sec:related}

\noindent \textbf{Activation-based interpretability} studies models through the representations they produce on selected inputs.
Sparse autoencoders learn dictionaries of interpretable features~\cite{bricken2023monosemanticity,rao2024discover}, although the features recovered can vary even across autoencoders trained on similar data~\cite{fel2025archetypal}.
Attention rollout and relevance propagation identify where information is aggregated across layers~\cite{abnar2020quantifying,chefer2021transformer}, but do not directly explain the token interactions encoded in the attention weights.
\citet{gandelsman2024interpreting} use CLIP's joint image--text space to assign textual descriptions to the attention heads in the final layers, while \citet{balasubramanian2024decomposing} extend this approach to other vision encoders by learning mappings into the same CLIP space.
Relational behavior has also been investigated in vision transformers fine-tuned on same--different tasks~\cite{lepori2024beyond}, through separately trained probes for same-object relations~\cite{li2025does}, and for left--right relations in small models trained from scratch~\cite{yamamoto2026left}.
Finally, \citet{lee2026decomposing} decompose the QK space of language models, but only with respect to predefined features, leaving part of the attention scores unexplained.
Overall, these approaches reveal what activations contain for given inputs rather than the actual computation fixed in the weights.
In contrast, \method decomposes the QK weight matrix directly from the model's weights, without data or training.

\noindent\textbf{Weight-based interpretability} has been studied mainly in language
models. \citet{elhage2021mathematical} introduce QK and value--output circuits, and
later works interpret weight matrices or their singular vectors through the
vocabulary~\cite{millidge2022singular,dar2023analyzing}, trace communication between
heads~\cite{merullo2024talking}, or damp spectral components of QK weight matrices to reduce
hallucinations~\cite{tiwari2026spectral}. The symmetric and skew-symmetric parts of QK
weight matrices have been used to study training~\cite{saponati2025underlying}, redesign
attention~\cite{jamil2026routing}, and control diffusion
models~\cite{cho2026balancing}. These works, however, do not extract from the weights alone computational units with a fixed geometric interpretation and query--key exchange behavior.
\method provides such units by decomposing each vision transformer QK weight matrix exactly into elementary line and plane operations.

\noindent \textbf{Weight-based interpretability of vision transformers} has primarily examined what information model components write to the representation, rather than how attention selects interactions between tokens.
\citet{gentile2026weights} decompose the VO matrices of CLIP's attention heads to characterize their contributions to the representation.
\citet{chen2026world} identify concept circuits using transcoders trained on ImageNet activations~\cite{deng2009imagenet} to approximate MLP computations.
However, because these circuits arise from a learned approximation, they provide only an indirect characterization of the model's original weights and the effects of attention.
In contrast, \method operates on the QK weight matrices, which determine how tokens interact through attention.

\noindent \textbf{Decomposing QK weight matrices of vision transformers} has so far relied primarily on SVD~\cite{pan2024dissecting,doshi2026bi}.
\citet{pan2024dissecting} characterize attention heads through a singular-value-weighted cosine similarity between query and key directions, and interpret singular modes through the images that maximize their responses.
\citet{doshi2026bi} instead classify singular modes according to whether they encode content, position, or both, using a statistical factorization of activations collected from images and evaluating the approach on two models.
However, a singular mode generally compares queries and keys along different directions, with no guaranteed exchange rule, making it harder to interpret (\cref{sec:method:prelim}). \method instead exposes, from the weights alone, elementary operations with a fixed geometric interpretation and exchange behavior, as they are symmetric or skew-symmetric by construction.

\begin{figure*}[!t]
\centering
\includegraphics[width=0.92\textwidth]{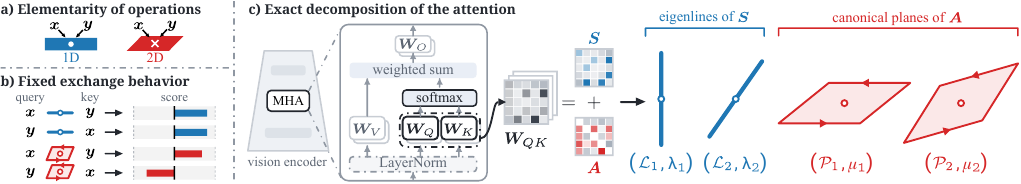}
\caption{%
\textbf{\method Overview.}
\textbf{(a) Elementarity.} A \textcolor{lineopcolor}{line operation} compares the query
$\vect{x}$ and key $\vect{y}$ tokens through their projections onto a shared line (1D), a
\textcolor{planeopcolor}{plane operation} through their projections onto a shared
oriented plane (2D).
\textbf{(b) Fixed exchange behavior.} Exchanging query and key leaves line scores
unchanged and flips the sign of plane scores.
\textbf{(c) Exact decomposition.} For each attention head,
$\WQK$ is split into its symmetric part $\Ssym$ and skew-symmetric part $\Askew$. The
eigenlines of $\Ssym$ define line operations $\mathcal{L}_i$ weighted by eigenvalues
$\lambda_i$, and the canonical planes of $\Askew$ define plane operations
$\mathcal{P}_j$ weighted by $\mu_j$; together they reproduce the attention scores
exactly (\cref{sec:method:decomposition}).
}
\label{fig:method}
\end{figure*}

\section{\texorpdfstring{\method}{ELPO}: Decomposing Attention into Elementary Operations}
\label{sec:method}

As shown in \cref{fig:method}, \method decomposes each head's QK weight matrix into a weighted
sum of line and plane operations that, unlike singular modes, compare both tokens
within a shared subspace. We first review QK interactions and the limits of SVD, and
formulate requirements for an interpretable decomposition (\cref{sec:method:prelim}).
We then introduce line and plane operations, which satisfy them
(\cref{sec:method:ops}), and prove that any QK weight matrix admits an exact and minimal decomposition into these operations (\cref{sec:method:decomposition}).

\subsection{QK Interactions and the Limits of SVD}
\label{sec:method:prelim}

\noindent \textbf{QK interactions.}
A vision transformer processes an image as $N$ tokens through $L$ layers, each containing a multi-head attention (MHA) module with $H$ heads~\cite{vaswani2017attention}.
In layer $l$, head $h$ projects each token $\vect{x} \in \mathbb{R}^{D}$ into a query $\WQ^{l,h}\vect{x}$ and a key $\WK^{l,h}\vect{x}$, where $\WQ^{l,h}, \WK^{l,h} \in \mathbb{R}^{d_h \times D}$.
For ease of notation, we omit projection biases, which can be absorbed into the projection matrices by appending a constant coordinate to each token~\cite{elhage2021mathematical}.
The head determines how strongly tokens attend to one another by computing their attention scores as dot products between queries and keys, scaled by $1/\sqrt{d_h}$ and normalized with a softmax.

The query and key projections affect attention scores exclusively through their product.
For a query token $\vect{x}$ and a key token $\vect{y}$, the unscaled score is:
\begin{equation}
  \big(\WQ^{l,h}\vect{x}\big)^{\!\top} \WK^{l,h}\vect{y} = \vect{x}^\top \WQK^{l,h} \vect{y},
  \:
  \WQK^{l,h} = \big(\WQ^{l,h}\big)^{\!\top} \WK^{l,h}.
  \label{eq:qk}
\end{equation}
Thus, each head computes a bilinear form defined by its QK weight matrix $\WQK^{l,h} \in \mathbb{R}^{D \times D}$, whose rank is at most $d_h$~\cite{elhage2021mathematical}.
For any invertible matrix $\matr{G} \in \mathbb{R}^{d_h \times d_h}$, replacing $\WQ^{l,h}$ with $\matr{G}^\top\WQ^{l,h}$ and $\WK^{l,h}$ with $\matr{G}^{-1}\WK^{l,h}$ leaves every score unchanged~\cite{pan2024dissecting}.
The projections provide just one of infinitely many equivalent factorizations of the same matrix, which is the natural object of study for understanding how attention routes information. Hereafter, we write $\WQK$ when the layer and head indices are unnecessary.

\noindent \textbf{Singular modes.} Previous weight-based decompositions of the QK weight matrix in vision transformers rely on SVD~\cite{pan2024dissecting,doshi2026bi}. SVD expresses the attention scores as a weighted sum of rank-one \textit{singular modes}:
\begin{equation}
	\vect{x}^\top \WQK \vect{y} = \sum_{i=1}^{r} \sigma_i \, (\vect{u}_i^\top \vect{x}) (\vect{v}_i^\top \vect{y}),
	\label{eq:svd}
\end{equation}
where $r = \operatorname{rank}(\WQK)$, $\sigma_i > 0$ are the nonzero singular values, and $\vect{u}_i, \vect{v}_i \in \mathbb{R}^{D}$ are the corresponding left and right singular vectors. Each mode contributes
to the attention score in proportion to the product of the projections of  \(\vect{x}\) and \(\vect{y}\) onto the left and right singular directions, respectively. These directions can be parallel, antiparallel, orthogonal, or form any intermediate angle, so the relationships captured by different modes can vary in their geometry and, consequently, in their semantic interpretation.

\noindent \textbf{Exchange behavior.}
A function $s$ obeys a fixed exchange rule if there exists a map $T$ such that $s(b,a)=T(s(a,b))$ for all inputs $a,b$. This is equivariance under input exchange~\cite{cohen2016group}. Many visual relations exhibit consistent behavior under exchange: reversing the order of two objects leaves ``same shape'' unchanged and turns ``to the left of'' into ``to the right of.'' In vision transformers, tokens represent image regions that may correspond to objects or object parts. Relations between tokens can therefore describe relations between the corresponding visual entities. If a token-pair score directly represents such a relation, reversing the order of its two token arguments should transform the score consistently with that relation's exchange behaviour. An SVD mode with noncollinear left and right singular vectors, however, has no fixed exchange rule. No single map $T$ takes $(\vect{u}_i^\top\vect{x})(\vect{v}_i^\top\vect{y})$ to $(\vect{u}_i^\top\vect{y})(\vect{v}_i^\top\vect{x})$ for all token pairs $\vect{x},\vect{y}\in\mathbb{R}^{D}$. This may limit the ability of an individual mode to directly represent visual relations with consistent behavior under exchange. By contrast, \method decomposes the QK weight matrix into elementary line and plane operations whose scores obey fixed exchange rules for all token pairs by construction.

\noindent \textbf{Design requirements.}
We seek a decomposition of the QK weight matrix into units satisfying three
requirements (\cref{fig:method}):
(i) \emph{elementarity}: each unit has the smallest nonzero rank compatible with its
exchange rule, so it cannot be split into simpler units;
(ii) \emph{fixed exchange behavior}: swapping query and key affects each unit's score in
the same way for all token pairs;
and (iii) \emph{exactness}: the units reconstruct the QK weight matrix exactly, using the
weights alone, without data or training.
Requirements (i) and (ii) lead to precisely two geometric primitives, line and plane
operations (\cref{sec:method:ops}), and (iii) holds for any QK weight matrix
(\cref{sec:method:decomposition}).

\subsection{Two Geometric Primitives: Lines and Planes}
\label{sec:method:ops}
We seek units whose exchange rule is guaranteed by construction and known from their form. Here we consider two rules: exchanging the tokens either leaves the score unchanged (symmetric) or reverses its sign (skew-symmetric). Elementarity requires the smallest nonzero rank compatible with each rule. The smallest possible rank for a symmetric unit is \emph{one}. Every symmetric rank-one matrix can be written as $\lambda\vect{q}\vect{q}^\top$, where $\lambda \in \mathbb{R}$ and $\vect{q} \in \mathbb{R}^{D}$ is a unit vector. Its bilinear score, $\lambda(\vect{q}^\top\vect{x})(\vect{q}^\top\vect{y})$, compares the projections of both tokens onto a \emph{shared line} and remains unchanged when they are exchanged. In contrast, the smallest rank for a skew-symmetric matrix is \emph{two}. A rank-two skew-symmetric matrix can be written as $\mu(\vect{a}\vect{b}^\top - \vect{b}\vect{a}^\top)$, where $\mu > 0$ and $\vect{a}, \vect{b} \in \mathbb{R}^{D}$ are orthonormal~\cite{horn1990matrix}. Its bilinear score is $\mu$ times the signed area of the parallelogram spanned by the token projections onto the \emph{shared oriented plane} defined by the ordered basis $(\vect{a}, \vect{b})$. Exchanging the tokens reverses the sign of the score.

Formally, an \emph{\LineOpFull} $\phiL$ computes the dot product of the projections onto a line $\lineL$ spanned by a unit vector $\vect{q}$, while an \emph{\PlaneOpFull} $\phiP$ computes the signed cross product of the projections onto an oriented plane $\planeP$ with orthonormal basis $(\vect{a}, \vect{b})$ 
(\cref{fig:method}a):
\begin{align}
  \phiL(\vect{x}, \vect{y}) &= (\vect{q}^\top\vect{x})(\vect{q}^\top\vect{y}) = \|\proj_{\lineL}\vect{x}\| \, \|\proj_{\lineL}\vect{y}\| \cos\alpha, \label{eq:lineop} \\
  \phiP(\vect{x}, \vect{y}) &= (\vect{a}^\top\vect{x})(\vect{b}^\top\vect{y}) - (\vect{b}^\top\vect{x})(\vect{a}^\top\vect{y}) \notag \\
  &= \|\proj_{\planeP}\vect{x}\| \, \|\proj_{\planeP}\vect{y}\| \sin\alpha, \label{eq:planeop}
\end{align}
where $\proj_{\lineL}$ and $\proj_{\planeP}$ denote the orthogonal projectors onto $\lineL$ and $\planeP$, respectively.
For nonzero projections, $\alpha$ denotes their relative angle.
For line operations, $\alpha \in \{0,\pi\}$ is the angle between $\proj_{\lineL}\vect{x}$ and $\proj_{\lineL}\vect{y}$.
For plane operations, $\alpha \in (-\pi,\pi]$ is the oriented angle from $\proj_{\planeP}\vect{x}$ to $\proj_{\planeP}\vect{y}$, with orientation determined by the ordered basis $(\vect{a},\vect{b})$.

\noindent\textbf{Exchange behavior.}
The two operations differ fundamentally in how they respond to exchanging the query and key:
\begin{equation}
  \phiL(\vect{x}, \vect{y}) = \phiL(\vect{y}, \vect{x}),
  \qquad
  \phiP(\vect{x}, \vect{y}) = -\phiP(\vect{y}, \vect{x}).
  \label{eq:exchange}
\end{equation}
Thus, {line operations are symmetric}, whereas {plane operations are skew-symmetric} by
construction. This separates interactions invariant to token order from those whose sign
encodes the direction of the interaction (\cref{fig:method}b).

Both operations combine a \emph{projection strength}, $\|\proj\vect{x}\|\,\|\proj\vect{y}\|$,
and an \emph{angular interaction}, $\cos\alpha$ for $\phiL$ and $\sin\alpha$ for $\phiP$.
For lines, $\cos\alpha \in \{-1,+1\}$: the response is positive when the projections
point in the same direction and negative otherwise. For planes, $\sin\alpha \in [-1,1]$
varies continuously with the oriented angle, vanishing for collinear projections and
peaking in magnitude for orthogonal ones. Both responses vanish when either token is
orthogonal to the shared subspace.

\noindent\textbf{Geometric invariance.}
Each elementary operation is characterized by its line or oriented plane, independently of the basis used to represent it (\supref{sec:supp:proofs}).
Projection selects the relevant components of the token representations, which then interact within the low-dimensional subspace through a geometric rule shared by all operations of the same type.
This shared geometry provides a common language for analyzing token interactions across heads, layers, and models (\cref{sec:experiments}).

\subsection{Exact and Minimal Decomposition of QK Weight Matrices}
\label{sec:method:decomposition}

We now address the third requirement, \emph{exactness}: every QK weight matrix can be reconstructed using the elementary line and plane operations defined above.
As shown in \cref{fig:method}c, the construction follows from the fact that every square matrix decomposes uniquely as~\cite{horn1990matrix}:
\begin{equation}
  \WQK = \underbrace{\tfrac{1}{2}\big(\WQK + \WQK^\top\big)}_{\Ssym} + \underbrace{\tfrac{1}{2}\big(\WQK - \WQK^\top\big)}_{\Askew}.
  \label{eq:split}
\end{equation}
The symmetric part $\Ssym$ assigns the same score to both orders of a token pair, $\vect{x}^\top \Ssym \vect{y} = \vect{y}^\top \Ssym \vect{x}$, whereas the skew-symmetric part $\Askew$ assigns opposite scores, $\vect{x}^\top \Askew \vect{y} = -\vect{y}^\top \Askew \vect{x}$.
Since this split is unique, and sums of symmetric or skew-symmetric matrices preserve their respective exchange behavior, any exact decomposition must therefore reconstruct $\Ssym$ using line operations and $\Askew$ using plane operations.
\Cref{thm:decomposition} establishes that this can always be achieved exactly, with the minimum number of operations of each type and using only the model's weights.

\begin{theorem}[Exact and minimal QK decomposition]
\label{thm:decomposition}
For any QK weight matrix $\WQK$ of rank $r$ and all tokens $\vect{x}, \vect{y} \in \mathbb{R}^{D}$,
\begin{equation}
  \vect{x}^\top \WQK \vect{y} = \sum_{i=1}^{m_S} \lambda_i \, \phi_{\lineL_i}(\vect{x}, \vect{y}) + \sum_{j=1}^{m_A} \mu_j \, \phi_{\planeP_j}(\vect{x}, \vect{y}),
  \label{eq:decomposition}
\end{equation}
where $\lineL_i$ are the eigenlines of $\Ssym$, spanned by its unit eigenvectors $\vect{q}_i$ with nonzero eigenvalues $\lambda_i$, and $\planeP_j$ are the oriented planes of the real canonical form
$\Askew = \sum_{j=1}^{m_A} \mu_j (\vect{a}_j\vect{b}_j^\top - \vect{b}_j\vect{a}_j^\top)$,
with positive weights $\mu_j$ and orthonormal vectors $\vect{a}_j, \vect{b}_j$.
The decomposition uses $m_S = \rank \Ssym \leq 2r$ line operations and
$m_A = \tfrac{1}{2}\rank \Askew \leq r$ plane operations, the minimum number of
operations of each type in any exact decomposition into lines and planes.
\end{theorem}

\noindent\textbf{Minimality and uniqueness.}
The decomposition is minimal because reconstructing $\Ssym$ requires at least $m_S = \rank \Ssym$ rank-one terms and reconstructing $\Askew$ requires at least $m_A = \tfrac{1}{2}\rank \Askew$ rank-two terms: our construction attains both bounds.
The resulting lines are pairwise orthogonal, as are the planes.
Moreover, when the nonzero eigenvalues of $\Ssym$ and the positive weights of $\Askew$ are distinct within their respective sets, the decomposition is unique up to ordering and equivalent basis choices.
The complete proof follows from the spectral theorem and the real canonical form (\supref{sec:supp:proofs}).

\noindent\textbf{Symmetric and directional contributions.}
Beyond exact reconstruction, the decomposition separates two fundamentally different contributions to attention.
For any token pair, the weighted sum of line operations equals the average of the scores obtained by exchanging the query and key, whereas the weighted sum of plane operations equals half their difference.
Thus, line operations capture the symmetric component of token interactions, while plane operations account for their asymmetry.
This provides a principled, weight-derived separation between symmetric and directional interactions, which we investigate empirically in the following section.

\section{Analyzing the Properties of \texorpdfstring{\method}{ELPO}}
\label{sec:experiments}

\method exposes elementary operations already implicit in the QK weight matrices of pretrained vision transformers.
We show that individual operations can predict visual relations in completely frozen models (\cref{sec:experiments:clevr}), can be characterized through natural-language concepts (\cref{sec:experiments:concepts}), and serve as efficient handles for adapting model behavior (\cref{sec:experiments:adaptation}).

Across \emph{all} experiments, we evaluate \method on \textbf{\nummodels} pretrained vision transformers from six model families, spanning three pretraining paradigms:
supervised ViT~\cite{dosovitskiy2021image} (B, L, H);
self-supervised MAE~\cite{he2022masked} (B, L, H), I-JEPA~\cite{assran2023self} (H), and DINOv2~\cite{oquab2024dinov2} (B, L);
and language-supervised CLIP~\cite{radford2021learning} (B, L, H) and SigLIP~2~\cite{tschannen2025siglip} (B, L).
For each model, we decompose every head's QK weight matrix using only pretrained weights, without data or training (\cref{sec:method:decomposition}). As a baseline, we apply SVD, the standard decomposition used in prior weight-based analyses~\cite{pan2024dissecting,doshi2026bi}, to the same matrices.
Images and annotations are used only to evaluate, interpret, or adapt the resulting operations, never to construct them.
Implementation details and checkpoints are in \supref{sec:supp:algorithms}.

\subsection{Predicting Visual Relations with Operations}
\label{sec:experiments:clevr}

We test whether the scores of individual operations extracted from pretrained QK weight matrices can predict visual relations between objects. Each operation serves directly as a standalone predictor, without additional model fine-tuning or a separately fitted classifier.

\noindent\textbf{Experimental protocol.}
We use the sign ($+$ or $-$) of a single \method operation to predict whether a relation holds between two objects in a visual scene.
To this end, we use CLEVR~\cite{johnson2017clevr}, a dataset of synthetic scenes with annotated object positions and attributes.
We evaluate seven binary relations between objects: four symmetric (\emph{same color}, \emph{same shape}, \emph{same material}, and \emph{same size}), and three directional (\emph{larger than}, \emph{right of}, and \emph{in front of}).

Our protocol consists of two stages.
First, for each relation, we use CLEVR's training split (1.44M object pairs) to \emph{select} the operation whose response sign best predicts that relation.
Specifically, at each layer, we represent each object in a scene by the patch token covering its center.
Each object pair thus yields a token pair $(\vect{x},\vect{y})$ labeled by whether the relation holds.
We evaluate every operation in the model on the token pairs at its layer.
We then select the operation whose response sign most accurately predicts the labels across the training split.
Crucially, this selection does not involve fitting a classifier or updating the model: predictions rely solely on the sign of the selected operation.
Second, we \emph{evaluate} the selected operation on CLEVR's held-out validation split (307K object pairs).
We apply the same protocol to SVD singular modes~\cite{pan2024dissecting,doshi2026bi} using \cref{eq:svd}.
Performance is measured using balanced accuracy (BA), where 50\% corresponds to chance.
Further details are provided in \supref{sec:supp:relations}.

\begin{figure*}[!t]
\begin{minipage}[t]{.48\textwidth}
  \vspace{0pt}
  \centering
  \includegraphics[width=\linewidth]{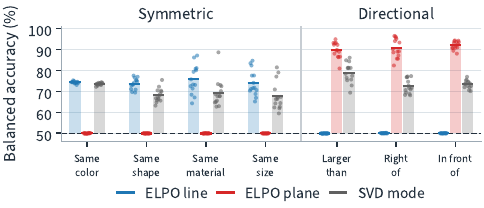}
  \captionof{figure}{\textbf{CLEVR relation prediction.} Held-out balanced accuracy: dots show \nummodels backbones, bars show means, and the dashed line marks chance.}
  \label{fig:relations}
\end{minipage}\hfill
\begin{minipage}[t]{.48\textwidth}
  \vspace{0pt}
  \centering
  \captionof{table}{\textbf{ELPO balanced accuracy (\%) by model family.} Lines are used for symmetric relations and planes for directional relations. Color is normalized per column; bold marks the best family.}
  \label{tab:relations}
  \vspace{2pt}
  \begingroup
\scriptsize\setlength{\tabcolsep}{2.3pt}\renewcommand{\arraystretch}{1.50}
\begin{tabular}{@{}l*{7}{r}@{}}
\toprule
& \multicolumn{4}{c}{Symmetric} & \multicolumn{3}{c}{Directional} \\
\cmidrule(lr){2-5}\cmidrule(l){6-8}
Family & Color & Shape & Material & Size & Larger & Right & Front \\
\midrule
ViT & \cellcolor[HTML]{C6DCEC}74.39 & \cellcolor[HTML]{DCEAF3}71.24 & \cellcolor[HTML]{DAE8F3}72.24 & \cellcolor[HTML]{C2DAEA}75.00 & \cellcolor[HTML]{EEA6A7}91.13 & \cellcolor[HTML]{FCEEEE}87.07 & \cellcolor[HTML]{FFFFFF}90.28 \\
MAE & \cellcolor[HTML]{84B4D6}\textbf{74.96} & \cellcolor[HTML]{9AC1DD}74.71 & \cellcolor[HTML]{EDF4F9}69.65 & \cellcolor[HTML]{84B4D6}\textbf{81.52} & \cellcolor[HTML]{E88889}\textbf{93.69} & \cellcolor[HTML]{E88889}\textbf{95.56} & \cellcolor[HTML]{E98A8B}93.80 \\
DINOv2 & \cellcolor[HTML]{FFFFFF}73.90 & \cellcolor[HTML]{8CB9D9}75.40 & \cellcolor[HTML]{8DBAD9}82.76 & \cellcolor[HTML]{D6E6F1}72.83 & \cellcolor[HTML]{F2B9B9}89.62 & \cellcolor[HTML]{E98A8A}95.40 & \cellcolor[HTML]{F9DEDE}91.27 \\
I-JEPA & \cellcolor[HTML]{E4EFF6}74.13 & \cellcolor[HTML]{FFFFFF}69.43 & \cellcolor[HTML]{FFFFFF}67.11 & \cellcolor[HTML]{A9CBE2}77.58 & \cellcolor[HTML]{EC999A}92.22 & \cellcolor[HTML]{FFFFFF}85.60 & \cellcolor[HTML]{EA8F8F}93.66 \\
CLIP & \cellcolor[HTML]{F4F8FB}74.00 & \cellcolor[HTML]{AACCE3}73.83 & \cellcolor[HTML]{B0CFE5}77.99 & \cellcolor[HTML]{FFFFFF}68.55 & \cellcolor[HTML]{F7D5D5}87.27 & \cellcolor[HTML]{FBECEC}87.23 & \cellcolor[HTML]{FDF7F7}90.54 \\
SigLIP 2 & \cellcolor[HTML]{DFEBF4}74.18 & \cellcolor[HTML]{84B4D6}\textbf{75.84} & \cellcolor[HTML]{84B4D6}\textbf{84.12} & \cellcolor[HTML]{FDFEFE}68.79 & \cellcolor[HTML]{FFFFFF}83.75 & \cellcolor[HTML]{F2BCBC}91.20 & \cellcolor[HTML]{E88889}\textbf{93.86} \\
\bottomrule
\end{tabular}
\endgroup

\end{minipage}
\end{figure*}

\newpage

\noindent\textbf{Line and plane operations capture different kinds of relations.}
\Cref{fig:relations} reveals a consistent separation between symmetric and directional relations.
Across models, \emph{line operations} achieve 74.4\% BA on symmetric relations, whereas \emph{plane operations} achieve 90.7\% on directional relations.
In contrast, line operations remain near chance on directional relations, and plane
operations on symmetric ones, for every model.
This is consistent with \cref{sec:method:ops}.

\noindent\textbf{\method outperforms SVD, especially on directional relations.}
For symmetric relations, line operations outperform SVD singular modes by 4.7 percentage points on average.
The advantage is substantially larger for directional relations: plane operations achieve 90.7\% BA, compared with 75.0\% for singular modes, a gain of 15.8 points.
This contrast also extends beyond synthetic scenes (see \supref{sec:experiments:spatial}).
On natural images from PASCAL VOC~\cite{everingham2010pascal}, individual plane operations distinguish patches lying to the left or right, or above or below, a reference patch.
Compared with singular modes, they reduce the corresponding spatial boundary error by 90.9\% on average.

\noindent\textbf{Relations exposed by \method vary across pretraining paradigms.}
As shown in \cref{tab:relations}, \emph{self-supervised} models (MAE~\cite{he2022masked}, I-JEPA~\cite{assran2023self}, and DINOv2~\cite{oquab2024dinov2}) have the highest mean BA across directional relations (93.0\%, versus 89.5\% for supervised and 88.8\% for language-supervised models), although SigLIP~2 leads on \emph{in front of}.
Conversely, \emph{language-supervised} models (CLIP~\cite{radford2021learning} and SigLIP~2~\cite{tschannen2025siglip}) perform best on ``\textit{same material}'' (80.4\% average BA versus 73.6\% for self-supervised models) and achieve the two lowest BAs on both size relations (at most 68.8\% on ``\textit{same size}'').
These trends are broadly consistent with previous findings that language-supervised models struggle with spatial relations~\cite{yuksekgonul2023when,kamath2023whats}, encode depth and surface orientation worse than self-supervised models~\cite{elbanani2024probing}, and recognize materials more reliably than sizes~\cite{zhao2022vlchecklist}.
Our analysis provides a complementary perspective by identifying these differences at the level of individual QK operations.

\subsection{Attributing Concepts to Operations}
\label{sec:experiments:concepts}

The geometry of an elementary operation specifies \emph{how} it compares two tokens, but not \emph{what visual content} is associated with its line or plane. We characterize individual operations in terms of this associated content, using captioned images to derive natural-language descriptors for each operation. We then combine these descriptors into topic summaries for each attention head.

\noindent\textbf{Experimental protocol.}
To characterize the visual content associated with an operation, we look for images whose tokens lie close to its line or plane. Since an operation only acts on the components
of the tokens within its subspace (\cref{eq:lineop,eq:planeop}), tokens far from it
barely contribute to its responses. We therefore measure each token's
\emph{participation} in an operation as the squared norm of its projection onto the
line or plane, $\|\proj_{\lineL}\hat{\vect{x}}\|^2$ or
$\|\proj_{\planeP}\hat{\vect{x}}\|^2$, where $\hat{\vect{x}}$ is the token at the input
of the attention layer, normalized to unit length. Participation lies in $[0,1]$ and
measures how much of a token falls within the subspace, independently of its
interaction partner.
For each elementary operation, we rank images from CC12M~\cite{changpinyo2021cc12m,captionemporium2024conceptual} by the mean participation of their tokens and retain the top $100$.
We then average the TF--IDF representations~\cite{salton1988term} of the corresponding captions to obtain a natural-language \emph{descriptor} of the visual concepts associated with the operation.
Notably, this attribution procedure requires neither encoder fine-tuning nor a learned mapping to a language embedding space.
We evaluate SVD singular modes~\cite{pan2024dissecting,doshi2026bi} using the same attribution procedure, with token participation defined as the mean squared projection onto their query and key singular vectors $\big[(\vect{u}_i^\top\hat{\vect{x}})^2 +
(\vect{v}_i^\top\hat{\vect{x}})^2\big]/2$.
Additional details in \supref{sec:supp:concepts:attribution}.

\begin{figure*}[!t]
  \centering
  \includegraphics[width=0.90\textwidth]{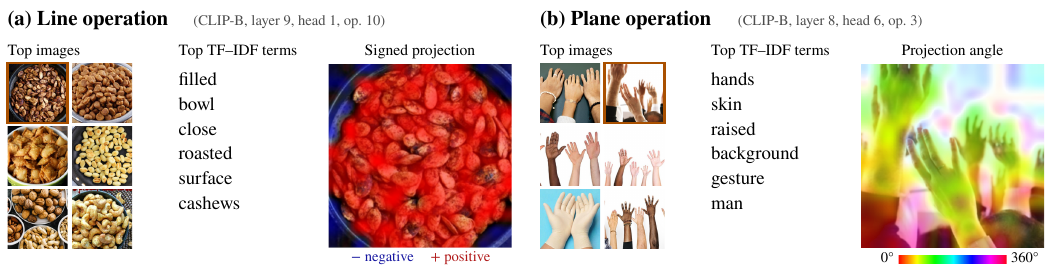}
  \caption{\textbf{Qualitative examples of a line and a plane in CLIP-B.}
  Each panel shows the top-six ranked ranking images and the six highest-weight terms from the operation's natural-language descriptor.
  We overlay token projections on the outlined image. For the line, red indicates a positive projection and blue a negative one; for the plane, hue gives the projection angle.}
  \label{fig:concepts}
\par\vspace{10pt}
\centering
\includegraphics[width=0.75\textwidth]{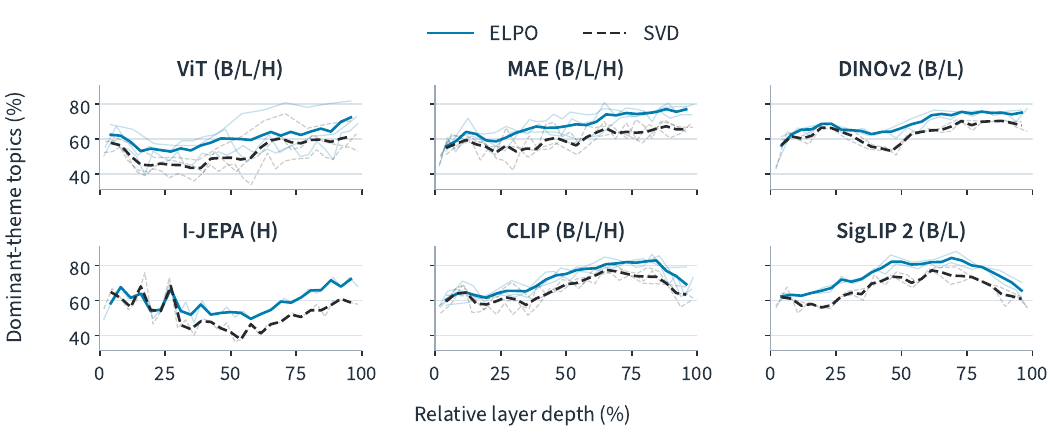}
\caption{%
\textbf{\method yields more coherent attention-head topics than SVD, especially in
deeper layers.}
Each panel shows one model family, with the percentage of head topics judged coherent
(describing a single identifiable theme) as a function of relative layer depth, for
\method and SVD.
Thin lines show individual models; thick lines show the family average.
}
\label{fig:topics}
\vspace{-8pt}
\end{figure*}

\noindent\textbf{Individual operations are associated with nameable visual concepts.}
\Cref{fig:concepts} illustrates two operations from CLIP ViT-B~\cite{radford2021learning} through their highest-ranking images, their highest-weight TF--IDF terms, and token projections.
The line operation is associated with images of bowls of nuts and snacks, with terms such as \emph{bowl}, \emph{roasted}, and \emph{cashews}.
In the illustrated image, token projections have opposite signs over the food and the bowl's rim.
The plane operation is matched with images featuring raised hands, consistent with terms including \emph{hands}, \emph{raised}, and \emph{gesture}.
Its overlay shows how projection angle varies across the hands and surrounding image.
Together, these examples demonstrate how the geometric interpretation of an operation can be complemented by a description of the visual content on which it acts.
Additional examples are provided in Supp.~\cref{fig:supp:qualitative}.

\noindent\textbf{From individual operations to attention-head topics.}
Because each attention head is exactly a weighted sum of elementary operations (\cref{thm:decomposition}), their descriptors provide a basis for characterizing the QK computation of an entire head. We summarize the visual concepts associated with each head by combining these descriptors into 16 topic vectors using weighted nonnegative matrix factorization (NMF)~\cite{lee1999learning}.
To emphasize operations with greater potential influence on attention scores, we weight each descriptor by the magnitude of the operation's coefficient, $|\lambda_i|$ or $|\mu_j|$, multiplied by its average token participation over CC12M.
We apply the same procedure to SVD singular modes, using their singular values $\sigma_i$ and average participation as weights.
Notably, unlike previous approaches that describe what attention heads write to the output representation~\cite{gandelsman2024interpreting,balasubramanian2024decomposing,gentile2026weights}, our topics characterize the visual content involved in the heads' QK interactions.
We provide the NMF objective and implementation details in \supref{sec:supp:concepts}.

\noindent\textbf{Elementary operations yield more coherent head topics.}
We evaluate the interpretability of head topics using GPT-6 Luna~\cite{openai2026gpt6luna}, following prior evidence that LLM-based coherence judgments correlate more strongly with human evaluations than conventional automatic metrics~\cite{stammbach2023revisiting} (prompts are in \supref{sec:supp:concepts}).
Given a topic's highest-weighted terms, the LLM-as-a-judge determines whether they describe a single identifiable theme, making the topic \emph{coherent}.
\Cref{fig:topics} plots the percentage of topics judged coherent as a function of layer depth. \method topics are more coherent than SVD topics in all \nummodels models, with an average coherence rate of 67.5\%, compared with 60.7\% for SVD (+6.8 points).
The gap opens after the first layers and widens with depth: it increases from an average of 4.3 points in the first third of the networks to 8.3 and 8.0 points in the middle and final thirds, respectively.
Thus, although both decompositions reconstruct exactly the same QK weight matrices, elementary operations provide a more effective basis for analyzing attention heads. %

\subsection{Adapting Models through Subspace Edits}
\label{sec:experiments:adaptation}

Having described the visual content associated with operation subspaces, we now use those subspaces to learn edits that adapt a pretrained model to a new task. 
We investigate this on three image classification benchmarks: DTD~\cite{cimpoi2014describing}, FGVC Aircraft~\cite{maji2013aircraft}, and Flowers102~\cite{nilsback2008flowers}.

\noindent\textbf{Operation-guided adaptation.}
We adapt each attention layer by rescaling token components along the subspaces of its
elementary operations. Let $\proj_j$ be the orthogonal projector onto the line or plane
of operation $j$, and $\mathcal{J}$ the set of adapted operations. Each token is
modified as
$\widetilde{\vect{x}} = \vect{x} + \sum_{j\in\mathcal{J}}\gamma_j\proj_j\vect{x}$,
where $\gamma_j$ is a learned scalar. %
Each operation thus costs a single parameter. We
initialize all $\gamma_j$~to~zero. %

\noindent\textbf{Experimental protocol.}
For each dataset, we first fit a linear classifier on top of the frozen backbone.
We then freeze both the backbone and classifier, training only the adaptation parameters.
We select the checkpoint with the highest validation accuracy and report its test accuracy.
We evaluate different parameter budgets, expressed in units of $b=LHd_h$, where $L$ is the number of layers and $Hd_h$ is the model width (\eg, $b=9{,}216$ parameters for ViT-B, approximately 0.01\% of its pretrained weights).
Since a layer contains at most $Hd_h$ plane operations and $2Hd_h$ line operations (\cref{thm:decomposition}), \method can adapt all plane operations of the model with a budget of $b$, all line operations with $2b$, or both with $3b$.

We compare \method against two established parameter-efficient adaptation approaches: \emph{LoRA}~\cite{hu2022lora}, which learns rank-one updates to the query projection of every layer ($2b$) or to its query and key projections ($4b$), and against \emph{SVFT}~\cite{lingam2024svft}, which tunes the singular values of the query projection ($b$) or of the query and key projections ($2b$) while keeping the singular vectors fixed.
Notably, rank-one updates to the query projections are the smallest LoRA configuration that adapts every layer, so LoRA cannot go below $2b$.
All methods follow the same training protocol.
Further details are provided in \supref{sec:supp:adaptation}.

\begin{figure*}[!t]
\centering
\includegraphics[width=0.81\textwidth]{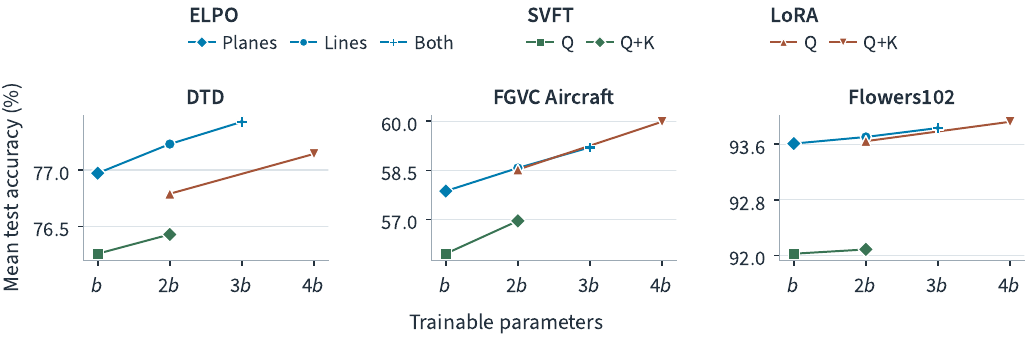}
\caption{%
\textbf{Mean test accuracy across DTD, FGVC Aircraft, and Flowers102} for all \nummodels models.
We compare \method with LoRA and SVD-SVFT at different parameter budgets.
\method adapts plane operations ($b$), line operations ($2b$), or both ($3b$).
}
\label{fig:adaptation}
\vspace{-8pt}
\end{figure*}

\noindent\textbf{Elementary operations enable parameter-efficient adaptation.}
\Cref{fig:adaptation} reports, for each dataset, the test accuracy averaged over the
\nummodels models as a function of the number of trainable parameters.
At the same budget of $2b$, adapting line operations outperforms both SVFT on
query and key and LoRA on the query on all three datasets.
The gap to SVFT is largest at the smallest budget: with only $b$ parameters, adapting
plane operations is more accurate than SVFT on every dataset, and on DTD and
Flowers102 it even matches or exceeds LoRA with twice as many parameters.
Adapting both operation types ($3b$) further improves accuracy, surpassing LoRA with
$4b$ parameters on DTD.
Together, these results show that the subspaces identified from the weights alone are
useful not only for interpreting pretrained attention, but also as a compact
parameterization for adapting it to new~tasks.

\vspace{-6pt}
\section{Conclusion}
\label{sec:conclusion}

We introduced \method, a training-free and data-free framework that exactly decomposes attention QK weight matrices into \emph{elementary line} and \emph{oriented-plane} operations.
Each operation has a fixed geometric interpretation and a guaranteed behavior under token exchange, providing a principled alternative to SVD singular modes.
Across \nummodels frozen vision transformers, we showed that individual line and plane operations can predict symmetric and directional object relations, respectively, without training a classifier and more accurately than SVD singular modes.
We also showed that elementary operations can be associated with visual concepts, yield more coherent attention-head descriptions than SVD, and enable parameter-efficient adaptation, matching LoRA while outperforming SVD-based approaches at comparable budgets.
Together, these results establish elementary geometric operations as interpretable and actionable units of attention.
By revealing how pretrained models relate image regions, \method lays the groundwork for understanding and modifying attention computations, as well as designing architectures with more explicit control over token interactions.

\pagebreak
\section*{Acknowledgments}

The authors acknowledge the CINECA award under the ISCRA initiative for the availability of high-performance computing resources and support.
This work was partially supported by the EU Horizon projects ELIAS (No. 101120237), ELLIOT (No. 101214398), and IAMI (No. 101168272), and by the FIS project GUIDANCE (No. FIS2023-03251).

\section*{LLM Usage Statement} %

Generative AI tools, including Anthropic Claude, OpenAI ChatGPT, and Google Gemini, were used to support various stages of this research.
Their use included drafting and refining manuscript text, reviewing the coverage and accuracy of related work and citations, assisting with code implementation and experimental design, and suggesting preliminary figure concepts and layouts.
Google Deep Review and OpenAI ChatGPT were also used to provide reviewer-style feedback on the manuscript.
AI-generated outputs were critically reviewed, refined, and validated by the authors, who retain full responsibility for the research methodology, experimental results, scientific claims, and final content of this work.

{
\small
\bibliographystyle{ieeenat_fullname}
\bibliography{main}

@string(CVPR= {IEEE Conf. Comput. Vis. Pattern Recog.})

@string(ECCV= {Eur. Conf. Comput. Vis.})

@string(ICLR = {Int. Conf. Learn. Represent.})

@string(CVPR  = {CVPR})

@string(ECCV  = {ECCV})

@string(ICLR  = {ICLR})

@inproceedings{gandelsman2024interpreting,
	title        = {Interpreting {CLIP}'s Image Representation via Text-Based Decomposition},
	author       = {Yossi Gandelsman and Alexei A. Efros and Jacob Steinhardt},
	year         = 2024,
	booktitle    = {Int. Conf. Learn. Represent. ({ICLR})}
}

@inproceedings{dosovitskiy2021image,
	title        = {An Image is Worth 16x16 Words: Transformers for Image Recognition at Scale},
	author       = {Alexey Dosovitskiy and Lucas Beyer and Alexander Kolesnikov and Dirk Weissenborn and Xiaohua Zhai and Thomas Unterthiner and Mostafa Dehghani and Matthias Minderer and Georg Heigold and Sylvain Gelly and Jakob Uszkoreit and Neil Houlsby},
	year         = 2021,
	booktitle    = {Int. Conf. Learn. Represent. ({ICLR})}
}

@inproceedings{radford2021learning,
	title        = {Learning Transferable Visual Models From Natural Language Supervision},
	author       = {Alec Radford and Jong Wook Kim and Chris Hallacy and Aditya Ramesh and Gabriel Goh and Sandhini Agarwal and Girish Sastry and Amanda Askell and Pamela Mishkin and Jack Clark and Gretchen Krueger and Ilya Sutskever},
	year         = 2021,
	booktitle    = {Int. Conf. Mach. Learn. ({ICML})},
	volume       = 139,
	pages        = {8748--8763}
}

@inproceedings{vaswani2017attention,
	title        = {Attention is All you Need},
	author       = {Ashish Vaswani and Noam Shazeer and Niki Parmar and Jakob Uszkoreit and Llion Jones and Aidan N. Gomez and Lukasz Kaiser and Illia Polosukhin},
	year         = 2017,
	booktitle    = {Adv. Neural Inform. Process. Syst. ({NeurIPS})},
	volume       = 30,
	pages        = {5998--6008}
}

@article{elhage2021mathematical,
	title        = {A Mathematical Framework for Transformer Circuits},
	author       = {Elhage, Nelson and Nanda, Neel and Olsson, Catherine and Henighan, Tom and Joseph, Nicholas and Mann, Ben and Askell, Amanda and Bai, Yuntao and Chen, Anna and Conerly, Tom and others},
	year         = 2021,
	journal      = {Transformer Circuits Thread},
	volume       = 1,
	number       = 1,
	pages        = {1--12}
}

@inproceedings{dar2023analyzing,
  author       = {Guy Dar and
                  Mor Geva and
                  Ankit Gupta and
                  Jonathan Berant},
  title        = {Analyzing Transformers in Embedding Space},
  booktitle    = {Annu. Meet. Assoc. Comput. Linguist. ({ACL})},
  pages        = {16124--16170},
  year         = {2023}
}

@misc{millidge2022singular,
	title        = {The singular value decompositions of transformer weight matrices are highly interpretable},
	author       = {Millidge, Beren and Black, Sid},
	year         = 2022,
	booktitle    = {AI Alignment Forum},
	pages        = 17,
    howpublished = "\url{https://www.lesswrong.com/posts/mkbGjzxD8d8XqKHzA}"
}

@inproceedings{rao2024discover,
	title        = {Discover-then-name: Task-agnostic concept bottlenecks via automated concept discovery},
	author       = {Rao, Sukrut and Mahajan, Sweta and B{\"o}hle, Moritz and Schiele, Bernt},
	year         = 2024,
	booktitle    = {Eur. Conf. Comput. Vis. ({ECCV})},
	pages        = {444--461}
}

@inproceedings{chefer2021transformer,
	title        = {Transformer Interpretability Beyond Attention Visualization},
	author       = {Hila Chefer and Shir Gur and Lior Wolf},
	year         = 2021,
	booktitle    = {{IEEE} Conf. Comput. Vis. Pattern Recog. ({CVPR})},
	pages        = {782--791}
}

@inproceedings{merullo2024talking,
	title        = {Talking Heads: Understanding Inter-Layer Communication in Transformer Language Models},
	author       = {Jack Merullo and Carsten Eickhoff and Ellie Pavlick},
	year         = 2024,
	booktitle    = {Adv. Neural Inform. Process. Syst. ({NeurIPS})}
}

@article{sharkey2025open,
	title        = {Open Problems in Mechanistic Interpretability},
	author       = {Lee Sharkey and Bilal Chughtai and Joshua Batson and Jack Lindsey and Jeffrey Wu and Lucius Bushnaq and Nicholas Goldowsky{-}Dill and Stefan Heimersheim and Alejandro Ortega and Joseph Isaac Bloom and Stella Biderman and Adri{\`{a}} Garriga{-}Alonso and Arthur Conmy and Neel Nanda and Jessica Rumbelow and Martin Wattenberg and Nandi Schoots and Joseph Miller and William Saunders and Eric J. Michaud and Stephen Casper and Max Tegmark and David Bau and Eric Todd and Atticus Geiger and Mor Geva and Jesse Hoogland and Daniel Murfet and Tom McGrath},
	year         = 2025,
	journal      = {Trans. Mach. Learn. Res.}
}

@inproceedings{hu2022lora,
	title        = {{LoRA}: Low-Rank Adaptation of Large Language Models},
	author       = {Edward J. Hu and Yelong Shen and Phillip Wallis and Zeyuan Allen{-}Zhu and Yuanzhi Li and Shean Wang and Lu Wang and Weizhu Chen},
	year         = 2022,
	booktitle    = {Int. Conf. Learn. Represent. ({ICLR})}
}

@inproceedings{cimpoi2014describing,
	title        = {Describing Textures in the Wild},
	author       = {M. Cimpoi and S. Maji and I. Kokkinos and S. Mohamed and and A. Vedaldi},
	year         = 2014,
	booktitle    = {{IEEE} Conf. Comput. Vis. Pattern Recog. ({CVPR})},
}

@article{bricken2023monosemanticity,
	title        = {Towards Monosemanticity: Decomposing Language Models With Dictionary Learning},
	author       = {Bricken, Trenton and Templeton, Adly and Batson, Joshua and Chen, Brian and Jermyn, Adam and Conerly, Tom and Turner, Nick and Anil, Cem and Denison, Carson and Askell, Amanda and Lasenby, Robert and Wu, Yifan and Kravec, Shauna and Schiefer, Nicholas and Maxwell, Tim and Joseph, Nicholas and Hatfield-Dodds, Zac and Tamkin, Alex and Nguyen, Karina and McLean, Brayden and Burke, Josiah E and Hume, Tristan and Carter, Shan and Henighan, Tom and Olah, Chris},
	year         = 2023,
	journal      = {Transformer Circuits Thread}
}

@inproceedings{deng2009imagenet,
	title        = {ImageNet: {A} large-scale hierarchical image database},
	author       = {Deng, Jia and Dong, Wei and Socher, Richard and Li, Li-Jia and Li, Kai and Fei-Fei, Li},
	year         = 2009,
	booktitle    = {{IEEE} Conf. Comput. Vis. Pattern Recog. ({CVPR})},
	pages        = {248--255}
}

@inproceedings{pan2024dissecting,
	title        = {Dissecting Query-Key Interaction in Vision Transformers},
	author       = {Pan, Xu and Philip, Aaron and Xie, Ziqian and Schwartz, Odelia},
	year         = 2024,
	booktitle      = {Adv. Neural Inform. Process. Syst. ({NeurIPS})},
}

@inproceedings{changpinyo2021cc12m,
  title = {{Conceptual 12M}: Pushing Web-Scale Image-Text Pre-Training To Recognize Long-Tail Visual Concepts},
  author = {Changpinyo, Soravit and Sharma, Piyush and Ding, Nan and Soricut, Radu},
  booktitle = {{IEEE} Conf. Comput. Vis. Pattern Recog. ({CVPR})},
  year = {2021},
}

@inproceedings{fel2025archetypal,
  title={Archetypal sae: Adaptive and stable dictionary learning for concept extraction in large vision models},
  author={Fel, Thomas and Lubana, Ekdeep Singh and Prince, Jacob S and Kowal, Matthew and Boutin, Victor and Papadimitriou, Isabel and Wang, Binxu and Wattenberg, Martin and Ba, Demba and Konkle, Talia},
  year=2025,
  booktitle={Int. Conf. Mach. Learn. ({ICML})},
}

@article{oquab2024dinov2,
  author       = {Maxime Oquab and
                  Timoth{\'{e}}e Darcet and
                  Th{\'{e}}o Moutakanni and
                  Huy V. Vo and
                  Marc Szafraniec and
                  Vasil Khalidov and
                  Pierre Fernandez and
                  Daniel Haziza and
                  Francisco Massa and
                  Alaaeldin El{-}Nouby and
                  Mido Assran and
                  Nicolas Ballas and
                  Wojciech Galuba and
                  Russell Howes and
                  Po{-}Yao Huang and
                  Shang{-}Wen Li and
                  Ishan Misra and
                  Michael Rabbat and
                  Vasu Sharma and
                  Gabriel Synnaeve and
                  Hu Xu and
                  Herv{\'{e}} J{\'{e}}gou and
                  Julien Mairal and
                  Patrick Labatut and
                  Armand Joulin and
                  Piotr Bojanowski},
  title        = {{DINOv2}: Learning Robust Visual Features without Supervision},
  journal      = {Trans. Mach. Learn. Res.},
  volume       = {2024},
  year         = {2024}
}

@inproceedings{gentile2026weights,
  author       = {Francesco Gentile and
                  Nicola Dall'Asen and
                  Francesco Tonini and
                  Massimiliano Mancini and
                  Lorenzo Vaquero and
                  Elisa Ricci},
  title        = {From Weights to Concepts: Data-Free Interpretability of {CLIP} via
                  Singular Vector Decomposition},
  booktitle    = {{IEEE} Conf. Comput. Vis. Pattern Recog. ({CVPR})},
  pages        = {2895--2906},
  year         = {2026}
}

@inproceedings{balasubramanian2024decomposing,
  author       = {Sriram Balasubramanian and
                  Samyadeep Basu and
                  Soheil Feizi},
  title        = {Decomposing and Interpreting Image Representations via Text in {ViTs} Beyond {CLIP}},
  booktitle    = {Adv. Neural Inform. Process. Syst. ({NeurIPS})},
  year         = {2024}
}

@inproceedings{lepori2024beyond,
  author       = {Michael A. Lepori and
                  Alexa R. Tartaglini and
                  Wai Keen Vong and
                  Thomas Serre and
                  Brenden M. Lake and
                  Ellie Pavlick},
  title        = {Beyond the Doors of Perception: Vision Transformers Represent Relations
                  Between Objects},
  booktitle    = {Adv. Neural Inform. Process. Syst. ({NeurIPS})},
  year         = {2024}
}

@inproceedings{li2025does,
  author       = {Yihao Li and
                  Saeed Salehi and
                  Lyle H. Ungar and
                  Konrad P. Kording},
  title        = {Does Object Binding Naturally Emerge in Large Pretrained Vision Transformers?},
  booktitle    = {Adv. Neural Inform. Process. Syst. ({NeurIPS})},
  year         = {2025}
}

@article{doshi2026bi,
  author       = {Fenil R. Doshi and
                  Thomas Fel and
                  Talia Konkle and
                  George A. Alvarez},
  title        = {Bi-Orthogonal Factor Decomposition for Vision Transformers},
  journal      = {CoRR},
  volume       = {abs/2601.05328},
  year         = {2026}
}

@inproceedings{yuksekgonul2023when,
  author       = {Mert Y{\"{u}}ksekg{\"{o}}n{\"{u}}l and
                  Federico Bianchi and
                  Pratyusha Kalluri and
                  Dan Jurafsky and
                  James Zou},
  title        = {When and Why Vision-Language Models Behave like Bags-Of-Words, and
                  What to Do About It?},
  booktitle    = {Int. Conf. Learn. Represent. ({ICLR})},
  year         = {2023}
}

@inproceedings{kamath2023whats,
  author       = {Amita Kamath and
                  Jack Hessel and
                  Kai{-}Wei Chang},
  title        = {What's ``Up'' with Vision-Language Models? Investigating Their Struggle with Spatial Reasoning},
  booktitle    = {Emp. Meth. Nat. Lang. Process. ({EMNLP})},
  pages        = {9161--9175},
  year         = {2023}
}

@inproceedings{he2022masked,
  author       = {Kaiming He and
                  Xinlei Chen and
                  Saining Xie and
                  Yanghao Li and
                  Piotr Doll{\'{a}}r and
                  Ross B. Girshick},
  title        = {Masked Autoencoders Are Scalable Vision Learners},
  booktitle    = {{IEEE} Conf. Comput. Vis. Pattern Recog. ({CVPR})},
  pages        = {15979--15988},
  year         = {2022}
}

@inproceedings{assran2023self,
  author       = {Mahmoud Assran and
                  Quentin Duval and
                  Ishan Misra and
                  Piotr Bojanowski and
                  Pascal Vincent and
                  Michael G. Rabbat and
                  Yann LeCun and
                  Nicolas Ballas},
  title        = {Self-Supervised Learning from Images with a Joint-Embedding Predictive
                  Architecture},
  booktitle    = {{IEEE} Conf. Comput. Vis. Pattern Recog. ({CVPR})},
  pages        = {15619--15629},
  year         = {2023}
}

@article{tschannen2025siglip,
  author       = {Michael Tschannen and
                  Alexey A. Gritsenko and
                  Xiao Wang and
                  Muhammad Ferjad Naeem and
                  Ibrahim Alabdulmohsin and
                  Nikhil Parthasarathy and
                  Talfan Evans and
                  Lucas Beyer and
                  Ye Xia and
                  Basil Mustafa and
                  Olivier J. H{\'{e}}naff and
                  Jeremiah Harmsen and
                  Andreas Steiner and
                  Xiaohua Zhai},
  title        = {{SigLIP} 2: Multilingual Vision-Language Encoders with Improved Semantic
                  Understanding, Localization, and Dense Features},
  journal      = {CoRR},
  volume       = {abs/2502.14786},
  year         = {2025}
}

@inproceedings{abnar2020quantifying,
  author       = {Samira Abnar and
                  Willem H. Zuidema},
  title        = {Quantifying Attention Flow in Transformers},
  booktitle    = {Annu. Meet. Assoc. Comput. Linguist. ({ACL})},
  pages        = {4190--4197},
  year         = {2020}
}

@inproceedings{yamamoto2026left,
  author       = {Takaki Yamamoto and
                  Chihiro Noguchi and
                  Toshihiro Tanizawa},
  title        = {Left-Right Symmetry Breaking in {CLIP}-style Vision-Language Models Trained on Synthetic Spatial-Relation Data},
  booktitle    = {Int. Conf. Mach. Learn. ({ICML})},
  year         = {2026}
}

@inproceedings{lee2026decomposing,
  author       = {Andrew Lee and
                  Yonatan Belinkov and
                  Fernanda B. Vi{\'{e}}gas and
                  Martin Wattenberg},
  title        = {Decomposing Query-Key Feature Interactions Using Contrastive Covariances},
  booktitle    = {Int. Conf. Mach. Learn. ({ICML})},
  year         = {2026}
}

@article{tiwari2026spectral,
  author       = {Karn Tiwari and
                  Varnith Chordia and
                  Prathosh A. P.},
  title        = {Spectral Query-Key Product Weight Steering for Training-Free {VLM} Hallucination Mitigation},
  journal      = {CoRR},
  volume       = {abs/2606.20419},
  year         = {2026}
}

@inproceedings{saponati2025underlying,
  author       = {Matteo Saponati and
                  Pascal Sager and
                  Pau Vilimelis Aceituno and
                  Thilo Stadelmann and
                  Benjamin F. Grewe},
  title        = {The Underlying Structures of Self-Attention: Symmetry, Directionality, and Emergent Dynamics in Transformer Training},
  booktitle    = {Int. Conf. Mach. Learn. ({ICML})},
  volume       = {267},
  year         = {2025}
}

@article{jamil2026routing,
  author       = {Shafayeth Jamil and
                  Rehan Kapadia},
  title        = {The Routing and Filtering Structure of Attention},
  journal      = {CoRR},
  volume       = {abs/2605.18826},
  year         = {2026}
}

@inproceedings{cho2026balancing,
  author       = {Hyunmin Cho and
                  Woo Kyoung Han and
                  Kyong Hwan Jin},
  title        = {Balancing Fidelity and Diversity in Diffusion Models via Symmetric Attention Decomposition: {H}opfield Perspective},
  booktitle    = {Int. Conf. Mach. Learn. ({ICML})},
  year         = {2026}
}

@inproceedings{chen2026world,
  author       = {Yanlin Chen and
                  Tang Li and
                  Xi Peng},
  title        = {``World Knowledge'' in the Weights: Reading Concept Circuits
                  of Vision Transformers},
  booktitle    = {Eur. Conf. Comput. Vis. ({ECCV})},
  year         = {2026}
}

@book{horn1990matrix,
	title        = {Matrix Analysis},
	author       = {Horn, Roger A. and Johnson, Charles R.},
	edition      = {1st},
	year         = 1990,
	publisher    = {Cambridge University Press}
}

@inproceedings{johnson2017clevr,
  author       = {Justin Johnson and
                  Bharath Hariharan and
                  Laurens van der Maaten and
                  Li Fei{-}Fei and
                  C. Lawrence Zitnick and
                  Ross B. Girshick},
  title        = {{CLEVR:} {A} Diagnostic Dataset for Compositional Language and Elementary Visual Reasoning},
  booktitle    = {{IEEE} Conf. Comput. Vis. Pattern Recog. ({CVPR})},
  pages        = {1988--1997},
  year         = {2017}
}

@misc{captionemporium2024conceptual,
  author = {{Caption Emporium}},
  title = {{conceptual-captions-cc12m-llavanext}},
  year = {2024},
  journal = {Hugging Face Dataset Repository},
  howpublished = {\url{https://huggingface.co/datasets/CaptionEmporium/conceptual-captions-cc12m-llavanext}},
}

@article{salton1988term,
  author       = {Gerard Salton and
                  Chris Buckley},
  title        = {Term-Weighting Approaches in Automatic Text Retrieval},
  journal      = {Inf. Process. Manag.},
  volume       = {24},
  number       = {5},
  pages        = {513--523},
  year         = {1988}
}

@article{lee1999learning,
	title        = {Learning the Parts of Objects by Non-Negative Matrix Factorization},
	author       = {Lee, Daniel D. and Seung, H. Sebastian},
	year         = 1999,
	journal      = {Nature},
	volume       = 401,
	number       = 6755,
	pages        = {788--791}
}

@inproceedings{stammbach2023revisiting,
  author       = {Dominik Stammbach and
                  Vil{\'{e}}m Zouhar and
                  Alexander Miserlis Hoyle and
                  Mrinmaya Sachan and
                  Elliott Ash},
  title        = {Revisiting Automated Topic Model Evaluation with Large Language Models},
  booktitle    = {Emp. Meth. Nat. Lang. Process. ({EMNLP})},
  pages        = {9348--9357},
  year         = {2023}
}

@misc{openai2026gpt6luna,
  author       = {{OpenAI}},
  title        = {{GPT-6 Luna}},
  year         = {2026},
  howpublished = {\url{https://developers.openai.com/api/docs/models/gpt-6-luna}},
  note         = {Accessed: 2026-11-15}
}

@article{everingham2010pascal,
  author       = {Mark Everingham and
                  Luc Van Gool and
                  Christopher K. I. Williams and
                  John M. Winn and
                  Andrew Zisserman},
  title        = {The {PASCAL} Visual Object Classes {(VOC)} Challenge},
  journal      = {Int. J. Comput. Vis.},
  volume       = {88},
  number       = {2},
  pages        = {303--338},
  year         = {2010}
}

@inproceedings{lingam2024svft,
  title = {{SVFT}: Parameter-Efficient Fine-Tuning with Singular Vectors},
  author = {Lingam, Vijay and Tejaswi, Atula and Vavre, Aditya and Shetty, Aneesh and Gudur, Gautham Krishna and Ghosh, Joydeep and Dimakis, Alex and Choi, Eunsol and Bojchevski, Aleksandar and Sanghavi, Sujay},
  booktitle = {Advances in Neural Information Processing Systems},
  volume = {37},
  pages = {41425--41446},
  year = {2024}
}

@article{maji2013aircraft,
  title = {Fine-Grained Visual Classification of Aircraft},
  author = {Maji, Subhransu and Rahtu, Esa and Kannala, Juho and Blaschko, Matthew and Vedaldi, Andrea},
  journal = {arXiv preprint arXiv:1306.5151},
  year = {2013}
}

@inproceedings{nilsback2008flowers,
  title = {Automated Flower Classification over a Large Number of Classes},
  author = {Nilsback, Maria-Elena and Zisserman, Andrew},
  booktitle = {Indian Conference on Computer Vision, Graphics and Image Processing},
  pages = {722--729},
  year = {2008}
}

@inproceedings{cohen2016group,
  title={Group equivariant convolutional networks},
  author={Cohen, Taco and Welling, Max},
  booktitle={International conference on machine learning},
  pages={2990--2999},
  year={2016},
  organization={PMLR}
}

@inproceedings{elbanani2024probing,
  author       = {Mohamed El Banani and
                  Amit Raj and
                  Kevis{-}Kokitsi Maninis and
                  Abhishek Kar and
                  Yuanzhen Li and
                  Michael Rubinstein and
                  Deqing Sun and
                  Leonidas J. Guibas and
                  Justin Johnson and
                  Varun Jampani},
  title        = {Probing the {3D} Awareness of Visual Foundation Models},
  booktitle    = {{IEEE} Conf. Comput. Vis. Pattern Recog. ({CVPR})},
  pages        = {21795--21806},
  year         = {2024}
}

@article{zhao2022vlchecklist,
  author       = {Tiancheng Zhao and
                  Tianqi Zhang and
                  Mingwei Zhu and
                  Haozhan Shen and
                  Kyusong Lee and
                  Xiaopeng Lu and
                  Jianwei Yin},
  title        = {{VL-CheckList}: Evaluating Pre-trained Vision-Language Models with Objects,
                  Attributes and Relations},
  journal      = {CoRR},
  volume       = {abs/2207.00221},
  year         = {2022}
}
}

\clearpage
\pagenumbering{arabic}
\newcount\suppLineOffset
\suppLineOffset=\value{linenumber}
\advance\suppLineOffset by -1
\renewcommand{\thelinenumber}{\fillzeros[3]{\numexpr\value{linenumber}-\suppLineOffset\relax}}
\hfuzz=0.1pt
\vfuzz=0.1pt
\setlength{\dbltextfloatsep}{12pt plus 2pt minus 2pt}
\renewcommand{\dbltopfraction}{.95}
\renewcommand{\dblfloatpagefraction}{.8}
\appendix
\counterwithin{equation}{section}
\counterwithin{figure}{section}
\counterwithin{table}{section}
\counterwithin{algorithm}{section}
\counterwithin{theorem}{section}
\counterwithin{proposition}{section}
\counterwithin{definition}{section}
\AtBeginEnvironment{algorithmic}{\small}
\makeatletter
\providecommand*{\theHALG@line}{}
\renewcommand*{\theHALG@line}{\theHalgorithm.\arabic{ALG@line}}
\setlength{\@fptop}{0pt}
\setlength{\@dblfptop}{0pt}
\setlength{\@dblfpsep}{12pt plus 2pt minus 2pt}
\makeatother

\maketitlesupplementary
\noindent
This supplementary material develops the geometry and exact decomposition underlying
\method, then provides the protocols and complete results for the experiments
in the main paper. \Cref{sec:supp:proofs} establishes the mathematical results
and algorithms; \cref{sec:supp:algorithms} identifies the software and model
checkpoints. The experimental sections follow the paper's progression from
predicting visual relations (\cref{sec:supp:relations}), through attributing
concepts (\cref{sec:supp:concepts}), to adapting models through operation
subspaces (\cref{sec:supp:adaptation}).

\vspace{1.1em}
\noindent{\large\bfseries Contents}\par
\titlecontents{section}[2em]{\addvspace{1em}\bfseries}
  {\contentslabel{2em}}{}{\titlerule*[.55em]{.}\contentspage}
\titlecontents{subsection}[2.8em]{\addvspace{.28em}\small}
  {\contentslabel{2.8em}}{}{\titlerule*[.55em]{.}\contentspage}
\titlecontents{subsubsection}[7.5em]{\addvspace{.22em}\small}
  {\contentslabel{3em}}{}{\titlerule*[.55em]{.}\contentspage}
\startcontents[supp]
\printcontents[supp]{}{1}{\setcounter{tocdepth}{2}}

\newcommand{\SuppModelCount}{14}
\newcommand{\SuppClevrSymmetricElpo}{74.4}
\newcommand{\SuppClevrSymmetricSvd}{69.7}
\newcommand{\SuppClevrSymmetricGap}{4.7}
\newcommand{\SuppClevrSymmetricWins}{54}
\newcommand{\SuppClevrSymmetricCount}{56}
\newcommand{\SuppClevrDirectionalElpo}{90.7}
\newcommand{\SuppClevrDirectionalSvd}{75.0}
\newcommand{\SuppClevrDirectionalGap}{15.8}
\newcommand{\SuppClevrDirectionalWins}{42}
\newcommand{\SuppClevrDirectionalCount}{42}
\newcommand{\SuppTopicDominantElpo}{67.5}
\newcommand{\SuppTopicDominantSvd}{60.7}
\newcommand{\SuppTopicDominantGap}{6.8}
\newcommand{\SuppTopicDominantWins}{14}
\newcommand{\SuppTopicDominantLayerWins}{280}
\newcommand{\SuppTopicDominantLayerCount}{308}
\newcommand{\SuppTuneDtdPlanesSvftElpo}{76.97}
\newcommand{\SuppTuneDtdPlanesSvftBaseline}{76.26}
\newcommand{\SuppTuneDtdPlanesSvftGap}{0.71}
\newcommand{\SuppTuneDtdPlanesSvftWins}{10}
\newcommand{\SuppTuneDtdLinesSvftElpo}{77.23}
\newcommand{\SuppTuneDtdLinesSvftBaseline}{76.43}
\newcommand{\SuppTuneDtdLinesSvftGap}{0.80}
\newcommand{\SuppTuneDtdLinesSvftWins}{10}
\newcommand{\SuppTuneDtdLinesLoraElpo}{77.23}
\newcommand{\SuppTuneDtdLinesLoraBaseline}{76.79}
\newcommand{\SuppTuneDtdLinesLoraGap}{0.44}
\newcommand{\SuppTuneDtdLinesLoraWins}{8}
\newcommand{\SuppTuneDtdBothLoraElpo}{77.43}
\newcommand{\SuppTuneDtdBothLoraBaseline}{77.14}
\newcommand{\SuppTuneDtdBothLoraGap}{0.28}
\newcommand{\SuppTuneDtdBothLoraWins}{8}
\newcommand{\SuppTuneAircraftPlanesSvftElpo}{57.87}
\newcommand{\SuppTuneAircraftPlanesSvftBaseline}{55.96}
\newcommand{\SuppTuneAircraftPlanesSvftGap}{1.91}
\newcommand{\SuppTuneAircraftPlanesSvftWins}{11}
\newcommand{\SuppTuneAircraftLinesSvftElpo}{58.57}
\newcommand{\SuppTuneAircraftLinesSvftBaseline}{56.96}
\newcommand{\SuppTuneAircraftLinesSvftGap}{1.62}
\newcommand{\SuppTuneAircraftLinesSvftWins}{11}
\newcommand{\SuppTuneAircraftLinesLoraElpo}{58.57}
\newcommand{\SuppTuneAircraftLinesLoraBaseline}{58.52}
\newcommand{\SuppTuneAircraftLinesLoraGap}{0.05}
\newcommand{\SuppTuneAircraftLinesLoraWins}{6}
\newcommand{\SuppTuneAircraftBothLoraElpo}{59.20}
\newcommand{\SuppTuneAircraftBothLoraBaseline}{59.98}
\newcommand{\SuppTuneAircraftBothLoraGap}{-0.78}
\newcommand{\SuppTuneAircraftBothLoraWins}{6}
\newcommand{\SuppTuneFlowersPlanesSvftElpo}{93.61}
\newcommand{\SuppTuneFlowersPlanesSvftBaseline}{92.03}
\newcommand{\SuppTuneFlowersPlanesSvftGap}{1.58}
\newcommand{\SuppTuneFlowersPlanesSvftWins}{8}
\newcommand{\SuppTuneFlowersLinesSvftElpo}{93.71}
\newcommand{\SuppTuneFlowersLinesSvftBaseline}{92.09}
\newcommand{\SuppTuneFlowersLinesSvftGap}{1.62}
\newcommand{\SuppTuneFlowersLinesSvftWins}{8}
\newcommand{\SuppTuneFlowersLinesLoraElpo}{93.71}
\newcommand{\SuppTuneFlowersLinesLoraBaseline}{93.64}
\newcommand{\SuppTuneFlowersLinesLoraGap}{0.06}
\newcommand{\SuppTuneFlowersLinesLoraWins}{4}
\newcommand{\SuppTuneFlowersBothLoraElpo}{93.83}
\newcommand{\SuppTuneFlowersBothLoraBaseline}{93.92}
\newcommand{\SuppTuneFlowersBothLoraGap}{-0.09}
\newcommand{\SuppTuneFlowersBothLoraWins}{4}
\newcommand{\SuppVocWins}{28}
\newcommand{\SuppVocCount}{28}
\newcommand{\SuppImageHeight}{224}
\newcommand{\SuppImageWidth}{224}
\newcommand{\SuppClevrHeight}{224}
\newcommand{\SuppClevrWidth}{336}
\newcommand{\SuppClevrTrainPairs}{1.44M}
\newcommand{\SuppClevrValPairs}{307K}
\newcommand{\SuppVocSelectionImages}{500}
\newcommand{\SuppVocTestingImages}{11,040}
\newcommand{\SuppVocElpoNmse}{0.142}
\newcommand{\SuppVocSvdNmse}{1.565}
\newcommand{\SuppVocReduction}{90.9}

\section{Elementary Operations and QK Decomposition}
\label{sec:supp:proofs}
\allowdisplaybreaks[2]

We begin in \cref{sec:supp:proofs:ops} by examining the geometry of the two elementary operations introduced in
\cref{sec:method:ops}. Next, in \cref{sec:supp:proofs:theorem}, we establish the exact decomposition, its
minimality, and the conditions for uniqueness. Finally, in \cref{sec:supp:algorithms:decomposition}, we describe how to
store and evaluate the decompositions of all heads in a layer, and present the
corresponding algorithms and correctness proofs.

\subsection{Elementary Line and Oriented-Plane Operations}
\label{sec:supp:proofs:ops}

Elementary line and oriented-plane operations form a geometric analogue of a low-level instruction set, in terms of which the bilinear computation underlying attention can be decomposed exactly. Both operations score a pair of tokens \(\vect{x}\) and \(\vect{y}\). The tokens are first projected onto a low-dimensional subspace: a line \(\mathcal L\) for line operations, and an oriented plane \(\mathcal P\) for plane operations. In both cases, the product of the norms of the projections acts as a non-negative scaling factor that modulates the magnitude of the score, while their relative orientation determines the sign.

\begin{definition}[Elementary Line Operation]
	Let \(\vect{x},\vect{y}\in\mathbb R^D\), and let
	\(\lineL\subseteq\mathbb{R}^D\) be a one-dimensional subspace. The
	\textbf{Elementary Line Operation} associated with \(\lineL\)
	is the function
	\[
	\phiL
	:\mathbb R^D\times\mathbb R^D\to\mathbb{R}
	\]
	defined for nonzero projections by
	\[
	\boxed{
		\phiL(\vect{x},\vect{y})
		:=
		\left\|\widetilde{\vect{x}}_{\lineL}\right\|
		\left\|\widetilde{\vect{y}}_{\lineL}\right\|
		\cos\!\left(
		\alpha_{\lineL}
		\bigl(
		\widetilde{\vect{x}}_{\lineL},
		\widetilde{\vect{y}}_{\lineL}
		\bigr)
		\right)
	}
	\]
	where
	\[
	\widetilde{\vect{x}}_{\lineL}
	:=
	\proj_{\lineL}\vect{x},
	\qquad
	\widetilde{\vect{y}}_{\lineL}
	:=
	\proj_{\lineL}\vect{y},
	\]
	and \(\proj_{\lineL}\in\mathbb R^{D\times D}\) denotes the orthogonal
	projection matrix onto \(\lineL\).

	Whenever
	\(\widetilde{\vect{x}}_{\lineL}\neq 0\) and
	\(\widetilde{\vect{y}}_{\lineL}\neq 0\), define
	\[
	\alpha_{\lineL}
	\bigl(
	\widetilde{\vect{x}}_{\lineL},
	\widetilde{\vect{y}}_{\lineL}
	\bigr)
	:=
	\begin{cases}
		0,
		&
		\widetilde{\vect{y}}_{\lineL}
		=
		\lambda\widetilde{\vect{x}}_{\lineL}
		\text{ for some }\lambda>0,
		\\[1mm]
		\pi,
		&
		\widetilde{\vect{y}}_{\lineL}
		=
		\lambda\widetilde{\vect{x}}_{\lineL}
		\text{ for some }\lambda<0.
	\end{cases}
	\]
	If either projected vector is zero, \(\phiL(\vect{x},\vect{y})=0\).
\end{definition}

For nonzero projections onto \(\lineL\), the cosine acts as a binary alignment factor: the angle can only be \(0\) or \(\pi\), and hence the cosine can only take the values \(+1\) or \(-1\). It rewards alignment with its maximum value \(+1\) when the projected vectors point in the same direction, as illustrated in panel (a) of \cref{fig:elementary-symmetric-skew-operations}, and assigns its minimum value \(-1\) when they point in opposite directions, as illustrated in panel (b). Thus, the cosine determines only the sign of the operation, whereas the product of the projection norms determines its scale.

If either projection is zero, the response vanishes in both input orders.
For nonzero projections, the operation is symmetric because exchanging the
inputs preserves their projection norms and relative direction along the line:
\[
\begin{aligned}
	\phiL(\vect{y},\vect{x})
	&=
	\left\|\widetilde{\vect{y}}_{\lineL}\right\|
	\left\|\widetilde{\vect{x}}_{\lineL}\right\|
	\cos\!\left(
	\alpha_{\lineL}
	\bigl(
	\widetilde{\vect{y}}_{\lineL},
	\widetilde{\vect{x}}_{\lineL}
	\bigr)
	\right)
	\\
	&=
	\left\|\widetilde{\vect{x}}_{\lineL}\right\|
	\left\|\widetilde{\vect{y}}_{\lineL}\right\|
	\cos\!\left(
	\alpha_{\lineL}
	\bigl(
	\widetilde{\vect{x}}_{\lineL},
	\widetilde{\vect{y}}_{\lineL}
	\bigr)
	\right)
	=
	\phiL(\vect{x},\vect{y}).
\end{aligned}
\]

The response depends only on the line \(\lineL\). Whether the two projections point in the same or in opposite directions is invariant to the chosen basis. In particular, if \(\vect{q}\) is a unit-norm vector spanning \(\lineL\),
then \(\vect{q}\) and its opposite, \(-\vect{q}\), induce the same orthogonal projector
onto \(\lineL\):
\[
\vect{q}\vect{q}^\top=(-\vect{q})(-\vect{q})^\top=\proj_{\lineL}.
\]

{
	\tikzset{
		operation heading/.style={
			font=\large\bfseries,
			align=center
		},
		panel title/.style={
			font=\small\bfseries,
			align=center
		},
		projected x/.style={
			-{Latex[length=2.5mm]},
			very thick,
			blue!70!black
		},
		projected y/.style={
			-{Latex[length=2.5mm]},
			very thick,
			red!75!black
		},
		vector label/.style={
			inner sep=1.5pt,
			outer sep=0pt
		},
		angle arc/.style={
			-{Latex[length=2mm]},
			thick,
			orange!85!black
		},
		formula box/.style={
			align=center,
			anchor=center,
			draw=black!65,
			fill=white,
			line width=0.55pt,
			rounded corners=0.8pt,
			inner xsep=7pt,
			inner ysep=5pt,
			font=\small
		}
	}
	
	\begin{figure*}[t]
		\centering
		\resizebox{0.78\linewidth}{!}{%
			\begin{tikzpicture}[>=Latex,line cap=round,line join=round]
				
				\node[operation heading] at (0,6.2)
				{Elementary Line Operation};
				
				\begin{scope}[xshift=-4cm]
					\node[panel title] at (0,5.55) {(a) Positive output};
					\coordinate (SP-O) at (0,4.35);
					\coordinate (SP-X) at (1.2,4.35);
					\coordinate (SP-Y) at (2.05,4.35);
					
					\draw[gray!70,line width=0.85pt]
					(-2.55,4.35) -- (2.55,4.35);
					\node[anchor=south,yshift=7pt] at (-2.32,4.35)
					{$\lineL$};
					
					\draw[projected y]
					(SP-O) -- (SP-Y)
					node[pos=1,anchor=south west,xshift=2pt,yshift=4pt,vector label]
					{$\widetilde{\vect{y}}_{\lineL}$};
					
					\draw[projected x]
					(SP-O) -- (SP-X)
					node[pos=1,anchor=north,yshift=-5pt,vector label]
					{$\widetilde{\vect{x}}_{\lineL}$};
					
					\fill (SP-O) circle (1.45pt);
					\node[anchor=north,yshift=-6pt] at (SP-O) {$0$};
					
					\node[formula box] at (0,3.15)
					{$\displaystyle
						\phiL(\vect{x},\vect{y})
						=
						\left\|\widetilde{\vect{x}}_{\lineL}\right\|
						\left\|\widetilde{\vect{y}}_{\lineL}\right\|
						\cos\!\left(\alpha_{\lineL}\right)
						>0$};
				\end{scope}
				
				\begin{scope}[xshift=4cm]
					\node[panel title] at (0,5.55) {(b) Negative output};
					\coordinate (SN-O) at (0,4.35);
					\coordinate (SN-X) at (1.65,4.35);
					\coordinate (SN-Y) at (-1.55,4.35);
					
					\draw[gray!70,line width=0.85pt]
					(-2.55,4.35) -- (2.55,4.35);
					\node[anchor=south,yshift=7pt] at (-2.32,4.35)
					{$\lineL$};
					
					\draw[projected x]
					(SN-O) -- (SN-X)
					node[pos=1,anchor=south west,xshift=2pt,yshift=4pt,vector label]
					{$\widetilde{\vect{x}}_{\lineL}$};
					
					\draw[projected y]
					(SN-O) -- (SN-Y)
					node[pos=1,anchor=south east,xshift=-2pt,yshift=4pt,vector label]
					{$\widetilde{\vect{y}}_{\lineL}$};
					
					\fill (SN-O) circle (1.45pt);
					\node[anchor=north,yshift=-6pt] at (SN-O) {$0$};
					
					\node[formula box] at (0,3.15)
					{$\displaystyle
						\phiL(\vect{x},\vect{y})
						=
						\left\|\widetilde{\vect{x}}_{\lineL}\right\|
						\left\|\widetilde{\vect{y}}_{\lineL}\right\|
						\cos\!\left(\alpha_{\lineL}\right)
						<0$};
				\end{scope}
				
				\draw[gray!35,line width=0.45pt]
				(-7.25,2.35) -- (7.25,2.35);
				
				\node[operation heading] at (0,1.75)
				{Elementary Oriented-Plane Operation};
				
				\begin{scope}[xshift=-4cm]
					\node[panel title] at (0,1.12) {(c) Positive output};
					\coordinate (AP-O) at (0,-1.45);
					\coordinate (AP-X) at (1.48,-1.12);
					\coordinate (AP-Y) at (-0.35,0.02);
					
					\filldraw[fill=gray!7,draw=gray!60,line width=0.85pt]
					(-1.85,-2.95) rectangle (1.85,0.75);
					\node[anchor=north east,fill=gray!7,inner sep=2pt]
					at (1.68,0.58) {$\planeP$};
					
					\draw[projected x]
					(AP-O) -- (AP-X)
					node[pos=1,anchor=south west,xshift=3pt,yshift=3pt,vector label]
					{$\widetilde{\vect{x}}_{\planeP}$};
					
					\draw[projected y]
					(AP-O) -- (AP-Y)
					node[pos=1,anchor=south east,xshift=-3pt,yshift=3pt,vector label]
					{$\widetilde{\vect{y}}_{\planeP}$};
					
					\draw[angle arc]
					(0.66,-1.30)
					arc[start angle=13,end angle=103,radius=0.68];
					
					\fill (AP-O) circle (1.45pt);
					\node[anchor=north east,xshift=-3pt,yshift=-5pt,
					fill=gray!7,inner sep=1pt] at (AP-O) {$0$};
					
					\node[formula box] at (0,-3.55)
					{$\displaystyle
						\phiP(\vect{x},\vect{y})
						=
						\left\|\widetilde{\vect{x}}_{\planeP}\right\|
						\left\|\widetilde{\vect{y}}_{\planeP}\right\|
						\sin\!\left(\alpha_{\planeP}\right)
						>0$};
				\end{scope}
				
				\begin{scope}[xshift=4cm]
					\node[panel title] at (0,1.12) {(d) Negative output};
					\coordinate (AN-O) at (0,-1.45);
					\coordinate (AN-X) at (1.48,-1.12);
					\coordinate (AN-Y) at (0.68,-2.72);
					
					\filldraw[fill=gray!7,draw=gray!60,line width=0.85pt]
					(-1.85,-2.95) rectangle (1.85,0.75);
					\node[anchor=north east,fill=gray!7,inner sep=2pt]
					at (1.68,0.58) {$\planeP$};
					
					\draw[projected x]
					(AN-O) -- (AN-X)
					node[pos=1,anchor=south west,xshift=3pt,yshift=3pt,vector label]
					{$\widetilde{\vect{x}}_{\planeP}$};
					
					\draw[projected y]
					(AN-O) -- (AN-Y)
					node[pos=1,anchor=south west,xshift=3pt,yshift=3pt,vector label]
					{$\widetilde{\vect{y}}_{\planeP}$};
					
					\draw[angle arc]
					(0.66,-1.30)
					arc[start angle=13,end angle=-62,radius=0.68];
					
					\fill (AN-O) circle (1.45pt);
					\node[anchor=north east,xshift=-3pt,yshift=-5pt,
					fill=gray!7,inner sep=1pt] at (AN-O) {$0$};
					
					\node[formula box] at (0,-3.55)
					{$\displaystyle
						\phiP(\vect{x},\vect{y})
						=
						\left\|\widetilde{\vect{x}}_{\planeP}\right\|
						\left\|\widetilde{\vect{y}}_{\planeP}\right\|
						\sin\!\left(\alpha_{\planeP}\right)
						<0$};
				\end{scope}
				
			\end{tikzpicture}%
		}
		\caption{
			\textbf{Signs of elementary line and oriented-plane operations.}
			In panels (a) and (b), the projections onto \(\lineL\) point in the same and in opposite directions, respectively. In panels (c) and (d), the orientation of \(\planeP\) is assumed to be counterclockwise, and the rotation from
			\(\widetilde{\vect{x}}_{\planeP}\) to \(\widetilde{\vect{y}}_{\planeP}\) is counterclockwise and clockwise, respectively. All projected vectors are assumed to be nonzero.
		}
		\label{fig:elementary-symmetric-skew-operations}
	\end{figure*}

\begin{definition}[Elementary Oriented-Plane Operation]
	Let \(\vect{x},\vect{y}\in\mathbb R^D\), and let
	\(\planeP\subseteq\mathbb{R}^D\) be a two-dimensional subspace
	equipped with a fixed orientation. The
	\textbf{Elementary Oriented-Plane Operation} associated with
	\(\planeP\) is the function
	\[
	\phiP
	:\mathbb R^D\times\mathbb R^D\to\mathbb{R}
	\]
	defined for nonzero projections by
	\[
	\boxed{
		\phiP(\vect{x},\vect{y})
		:=
		\left\|\widetilde{\vect{x}}_{\planeP}\right\|
		\left\|\widetilde{\vect{y}}_{\planeP}\right\|
		\sin\!\left(
		\alpha_{\planeP}
		\bigl(
		\widetilde{\vect{x}}_{\planeP},
		\widetilde{\vect{y}}_{\planeP}
		\bigr)
		\right)
	},
	\]
	where
	\[
	\widetilde{\vect{x}}_{\planeP}
	:=
	\proj_{\planeP}\vect{x},
	\qquad
	\widetilde{\vect{y}}_{\planeP}
	:=
	\proj_{\planeP}\vect{y},
	\]
	and \(\proj_{\planeP}\in\mathbb R^{D\times D}\) denotes the orthogonal
	projection matrix onto \(\planeP\).

	Whenever
	\(\widetilde{\vect{x}}_{\planeP}\neq 0\) and
	\(\widetilde{\vect{y}}_{\planeP}\neq 0\), define
	\[
	\alpha_{\planeP}
	\bigl(
	\widetilde{\vect{x}}_{\planeP},
	\widetilde{\vect{y}}_{\planeP}
	\bigr)
	:=
	\measuredangle_{\planeP}
	\bigl(
	\widetilde{\vect{x}}_{\planeP},
	\widetilde{\vect{y}}_{\planeP}
	\bigr)
	\in(-\pi,\pi]
	\]
	as the oriented angle from \(\widetilde{\vect{x}}_{\planeP}\) to
	\(\widetilde{\vect{y}}_{\planeP}\), measured according to the fixed
	orientation of \(\planeP\). If either projected vector is zero,
	\(\phiP(\vect{x},\vect{y})=0\).
\end{definition}

For nonzero projections onto \(\planeP\), the sine acts as an oriented orthogonality factor. It rewards orthogonality with its maximum value \(+1\) when the projections are orthogonal and the rotation from \(\widetilde{\vect{x}}_{\planeP}\) to \(\widetilde{\vect{y}}_{\planeP}\) agrees with the chosen orientation of \(\planeP\). It attains its minimum
value \(-1\) when the projections are orthogonal but the corresponding rotation is opposite to the chosen orientation, and it vanishes when the projections are parallel or antiparallel. Positive and negative configurations are illustrated in panels (c) and (d), respectively, of \cref{fig:elementary-symmetric-skew-operations}.
Thus, the sine determines the sign of the operation and modulates its magnitude according to the angular separation of the projections, while the product of their norms provides a nonnegative scale factor.

If either projection is zero, the response vanishes in both input orders.
For nonzero projections, exchanging the inputs reverses the oriented angle
and therefore reverses the sign of its sine. Thus, the operation is skew-symmetric:
\[
\begin{aligned}
	\phiP(\vect{y},\vect{x})
	&=
	\left\|\widetilde{\vect{y}}_{\planeP}\right\|
	\left\|\widetilde{\vect{x}}_{\planeP}\right\|
	\sin\!\left(
	\alpha_{\planeP}
	\bigl(
	\widetilde{\vect{y}}_{\planeP},
	\widetilde{\vect{x}}_{\planeP}
	\bigr)
	\right)
	\\
	&=
	-
	\left\|\widetilde{\vect{x}}_{\planeP}\right\|
	\left\|\widetilde{\vect{y}}_{\planeP}\right\|
	\sin\!\left(
	\alpha_{\planeP}
	\bigl(
	\widetilde{\vect{x}}_{\planeP},
	\widetilde{\vect{y}}_{\planeP}
	\bigr)
	\right)\\
	&=
	-\phiP(\vect{x},\vect{y}).
\end{aligned}
\]

The response is invariant under a change of orthonormal basis that preserves the orientation of \(\planeP\). In particular, if \((\vect{a},\vect{b})\) is an orthonormal basis consistent with the chosen orientation of \(\planeP\), then any rotated basis \((\vect{a}',\vect{b}')\) induces the same orthogonal projector onto \(\planeP\):
\[
\vect{a}'\vect{a}'{}^\top+\vect{b}'\vect{b}'{}^\top
=
\vect{a}\vect{a}^\top+\vect{b}\vect{b}^\top
=
\proj_{\planeP}.
\]
Furthermore, because both basis vectors are rotated by the same angle, the orientation of \(\planeP\) and the relative oriented angle between the projected vectors are preserved.
}

\subsection{Exactness, Minimality, and Uniqueness of the QK Decomposition}
\label{sec:supp:proofs:theorem}

We now prove \cref{thm:decomposition}. Write
\(T_{\WQK}(\vect{x},\vect{y})=\vect{x}^{\top}\WQK\vect{y}\) and
let \(r=\rank(\WQK)\). 

\begin{proof}[Proof of exactness in \cref{thm:decomposition}]
Decompose \(\WQK\) uniquely into its symmetric and skew-symmetric components:
\[
\begin{gathered}
\WQK=\Ssym+\Askew,
\\
\Ssym:=\frac{\WQK+\WQK^\top}{2},
\\
\Askew:=\frac{\WQK-\WQK^\top}{2}.
\end{gathered}
\]
Then \(\Ssym^\top=\Ssym\), \(\Askew^\top=-\Askew\), and
\[
T_{\WQK}(\vect{x},\vect{y})=\vect{x}^\top\Ssym\vect{y}+\vect{x}^\top\Askew\vect{y}.
\]

Let
\[
r_S:=\rank(\Ssym).
\]
By the spectral theorem for real symmetric matrices, there exist nonzero
real eigenvalues \(\lambda_1,\ldots,\lambda_{r_S}\) and corresponding
orthonormal eigenvectors \(\vect{q}_1,\ldots,\vect{q}_{r_S}\) such that
\[
\Ssym=
\sum_{i=1}^{r_S}
\lambda_i \vect{q}_i \vect{q}_i^\top.
\]
For each \(i\), define the eigenline
\[
\lineL_i:=\operatorname{span}\{\vect{q}_i\}.
\]
The orthonormality of the eigenvectors implies that these lines are
pairwise orthogonal, and their orthogonal projection matrices are
\[
\proj_{\lineL_i}=\vect{q}_i \vect{q}_i^\top.
\]

Consider the elementary line operations associated with these lines. For nonzero projections,
\[
\begin{aligned}
\phi_{\lineL_i}(\vect{x},\vect{y})
&=
\left\|\proj_{\lineL_i}\vect{x}\right\|
\left\|\proj_{\lineL_i}\vect{y}\right\|
\cos\!\left(
\alpha_{\lineL_i}
\left(\proj_{\lineL_i}\vect{x},\proj_{\lineL_i}\vect{y}\right)
\right)\\
&=
\left(\proj_{\lineL_i}\vect{x}\right)^\top
\left(\proj_{\lineL_i}\vect{y}\right)\\
&=
\vect{x}^\top \proj_{\lineL_i}\vect{y}\\
&=
(\vect{q}_i^\top \vect{x})(\vect{q}_i^\top \vect{y}).
\end{aligned}
\]
The coordinate expression also vanishes if either projection is zero. It follows that
\[
\begin{aligned}
\vect{x}^\top\Ssym\vect{y}
&=
\sum_{i=1}^{r_S}
\lambda_i(\vect{q}_i^\top \vect{x})(\vect{q}_i^\top \vect{y})\\
&=
\sum_{i=1}^{r_S}
\lambda_i\phi_{\lineL_i}(\vect{x},\vect{y}).
\end{aligned}
\]
Set
\[
m_S:=r_S.
\]
Then,
\[
\begin{aligned}
m_S
&=\rank(\Ssym)\\
&=\rank(\WQK+\WQK^\top)\\
&\leq
\rank(\WQK)+\rank(\WQK^\top)
=2r.
\end{aligned}
\]

Next, let
\[
r_A:=\rank(\Askew).
\]
By the canonical form of real skew-symmetric matrices, \(r_A\) is even
and there exist positive canonical coefficients
\[
\mu_1,\ldots,\mu_{r_A/2}>0
\]
and an orthonormal collection of canonical pairs
\[
(\vect{a}_1,\vect{b}_1),\ldots,(\vect{a}_{r_A/2},\vect{b}_{r_A/2})
\]
such that
\[
\Askew=
\sum_{j=1}^{r_A/2}
\mu_j
\left(\vect{a}_j\vect{b}_j^\top-\vect{b}_j\vect{a}_j^\top\right).
\]
For each \(j\), define the plane
\[
\planeP_j:=\operatorname{span}\{\vect{a}_j,\vect{b}_j\},
\]
and equip \(\planeP_j\) with the orientation induced by the ordered
orthonormal basis \((\vect{a}_j,\vect{b}_j)\). Because all canonical vectors are
orthonormal, the planes \(\planeP_1,\ldots,\planeP_{r_A/2}\) are
pairwise orthogonal. Their orthogonal projection matrices are
\[
\proj_{\planeP_j}=\vect{a}_j\vect{a}_j^\top+\vect{b}_j\vect{b}_j^\top.
\]

The coordinate vectors of the projections of \(\vect{x}\) and \(\vect{y}\) onto
\(\planeP_j\), expressed in the ordered basis \((\vect{a}_j,\vect{b}_j)\), are
\[
\begin{pmatrix}
\vect{a}_j^\top \vect{x}\\
\vect{b}_j^\top \vect{x}
\end{pmatrix},
\qquad
\begin{pmatrix}
\vect{a}_j^\top \vect{y}\\
\vect{b}_j^\top \vect{y}
\end{pmatrix}.
\]
Consider the elementary oriented-plane operations associated with these planes. For nonzero projections,
\[
\begin{aligned}
\phi_{\planeP_j}(\vect{x},\vect{y})
&=
\left\|\proj_{\planeP_j}\vect{x}\right\|
\left\|\proj_{\planeP_j}\vect{y}\right\|
\sin\!\left(
\alpha_{\planeP_j}
\left(\proj_{\planeP_j}\vect{x},\proj_{\planeP_j}\vect{y}\right)
\right)\\
&=
\det
\begin{pmatrix}
\vect{a}_j^\top \vect{x} & \vect{a}_j^\top \vect{y}\\
\vect{b}_j^\top \vect{x} & \vect{b}_j^\top \vect{y}
\end{pmatrix}\\
&=
(\vect{a}_j^\top \vect{x})(\vect{b}_j^\top \vect{y})
-(\vect{b}_j^\top \vect{x})(\vect{a}_j^\top \vect{y})\\
&=
\vect{x}^\top
\left(\vect{a}_j\vect{b}_j^\top-\vect{b}_j\vect{a}_j^\top\right)\vect{y}.
\end{aligned}
\]
The coordinate expression also vanishes if either projection is zero. It follows that
\[
\begin{aligned}
\vect{x}^\top\Askew\vect{y}
&=
\sum_{j=1}^{r_A/2}
\mu_j
\vect{x}^\top
\left(\vect{a}_j\vect{b}_j^\top-\vect{b}_j\vect{a}_j^\top\right)\vect{y}\\
&=
\sum_{j=1}^{r_A/2}
\mu_j\phi_{\planeP_j}(\vect{x},\vect{y}).
\end{aligned}
\]
Set
\[
m_A:=\frac{r_A}{2}.
\]
As for the symmetric component,
\[
\begin{aligned}
m_A
&=\frac{1}{2}\rank(\Askew)\\
&=\frac{1}{2}\rank(\WQK-\WQK^\top)\\
&\leq
\frac{1}{2}
\left(
\rank(\WQK)+\rank(\WQK^\top)
\right)
=r.
\end{aligned}
\]
Consequently,
\[
m:=m_S+m_A\leq 2r+r=3r.
\]
Combining the symmetric and skew-symmetric components gives  the equation of \cref{thm:decomposition}:
\[
\begin{aligned}
T_{\WQK}(\vect{x},\vect{y})
&=\vect{x}^\top\Ssym\vect{y}+\vect{x}^\top\Askew\vect{y}\\
&=
\sum_{i=1}^{m_S}
\lambda_i\phi_{\lineL_i}(\vect{x},\vect{y})
+
\sum_{j=1}^{m_A}
\mu_j\phi_{\planeP_j}(\vect{x},\vect{y}).
\end{aligned}
\]
\end{proof}

\begin{proof}[Proof of minimality in \cref{thm:decomposition}]
The unique symmetric and skew-symmetric split in \cref{eq:split} requires
the weighted line kernels to sum to \(\Ssym\) and the weighted plane
kernels to sum to \(\Askew\). Each line kernel has rank one and each plane
kernel has rank two. By rank subadditivity, any exact decomposition uses at
least \(\rank(\Ssym)\) line operations and \(\rank(\Askew)/2\) plane operations.
The construction above attains both lower bounds.
\end{proof}

\begin{proposition}[Uniqueness of the orthogonal decomposition]
\label{prop:uniqueness}
Suppose the nonzero eigenvalues of \(\Ssym\) are distinct and the positive
canonical weights of \(\Askew\) are distinct. Among exact decompositions
with pairwise orthogonal lines, pairwise orthogonal planes, nonzero line
weights, and positive plane weights, the weighted lines and oriented planes
are unique up to ordering and equivalent choices of spanning vectors.
\end{proposition}

\begin{proof}
By \cref{eq:split}, the line kernels must sum to \(\Ssym\). In an
orthogonal line decomposition, each line is an eigenspace for its nonzero
coefficient. The spectral theorem and the simple nonzero eigenvalues identify
each line and its coefficient.

For the plane kernels, let
\(\matr{J}_j=\vect{a}_j\vect{b}_j^\top-\vect{b}_j\vect{a}_j^\top\)
in any orthogonal plane decomposition of \(\Askew\). Each kernel vanishes
on the orthogonal complement of its plane and is an orthogonal rotation on
its plane. Hence
\[
\Askew^\top\Askew
=\sum_j\mu_j^2\proj_{\planeP_j}.
\]
Applied to the canonical form, this identity gives one two-dimensional
eigenspace for each nonzero eigenvalue \(\mu_j^2\), since the positive
weights are distinct. In any orthogonal decomposition, the corresponding
plane is that eigenspace and its weight is the positive square root.
Restricting \(\Askew\) to that plane and dividing by \(\mu_j\) gives its
oriented kernel \(\matr{J}_j\). This determines the orientation. The equivalent
line signs and oriented-plane bases are those described in
\cref{sec:supp:proofs:ops}.
\end{proof}

\subsection{Decomposition Algorithms and Correctness}
\label{sec:supp:algorithms:decomposition}

\subsubsection{Pseudocode}

In the pseudocode, a row of \(\matr{X}\) is one input token, with \(N\) denoting the number of tokens.

\begin{algorithm*}[tp]
	\caption{\textsc{DecomposeHead}: decomposition of a single attention head}
	\label{alg:decompose-head}
	\begin{algorithmic}[1]
		\Require \(\WK^{(h)},\WQ^{(h)}\in\mathbb{R}^{d_h\times D}\)
		\Ensure \(\matr{W}_S^{(h)}\in\mathbb{R}^{m_S^{(h)}\times D}\) and
		\(\matr{W}_{A,\mathrm{left}}^{(h)},\matr{W}_{A,\mathrm{right}}^{(h)}
		\in\mathbb{R}^{m_A^{(h)}\times D}\)
		\Ensure \(\vect{w}_S^{(h)}\in\mathbb{R}^{m_S^{(h)}}\) and
		\(\vect{w}_A^{(h)}\in\mathbb{R}^{m_A^{(h)}}\)
		\State \(\WQK^{(h)}\gets \WQ^{(h)\top}\WK^{(h)}\)
		\State \(\Ssym^{(h)}\gets \bigl(\WQK^{(h)}+\WQK^{(h)\top}\bigr)/2\)
		\State \(\Askew^{(h)}\gets \bigl(\WQK^{(h)}-\WQK^{(h)\top}\bigr)/2\)
		\State Compute the reduced eigendecomposition of \(\Ssym^{(h)}\),
		retaining only nonzero eigenpairs:
		\Statex \hspace{\algorithmicindent}
		\(\Ssym^{(h)}=\matr{P}^{(h)\top}\Lambda^{(h)}\matr{P}^{(h)}\), where
		\(\Lambda^{(h)}=\operatorname{diag}
		\bigl(\lambda_1^{(h)},\ldots,\lambda_{m_S^{(h)}}^{(h)}\bigr)\)
		\Statex \hspace{\algorithmicindent}
		with \(\matr{P}^{(h)}\in\mathbb{R}^{m_S^{(h)} \times D}\) and
		\(m_S^{(h)}=\rank\bigl(\Ssym^{(h)}\bigr)\)
		\State Compute the reduced real canonical form of \(\Askew^{(h)}\),
		retaining only nonzero blocks and their basis-vector pairs:
		\Statex \hspace{\algorithmicindent}
		\(\Askew^{(h)}=\matr{T}^{(h)\top}\Sigma^{(h)}\matr{T}^{(h)}\), with
		\(\matr{T}^{(h)}\in\mathbb{R}^{2m_A^{(h)}\times D}\)
		\Statex \hspace{\algorithmicindent}
		and \(\Sigma^{(h)}=\operatorname{blockdiag}
		\bigl(\mu_1^{(h)}J,\ldots,\mu_{m_A^{(h)}}^{(h)}J\bigr)\),
		where \(J=\left(\begin{smallmatrix}0&1\\-1&0\end{smallmatrix}\right)\)
		\Statex \hspace{\algorithmicindent}
		and \(m_A^{(h)}=\rank\bigl(\Askew^{(h)}\bigr)/2\)
		\State \(\matr{W}_S^{(h)}\gets \matr{P}^{(h)}\)
		\State \(\matr{W}_{A,\mathrm{left}}^{(h)}\gets\) rows
		\(0,2,\ldots,2m_A^{(h)}-2\) of \(\matr{T}^{(h)}\) (even)
		\State \(\matr{W}_{A,\mathrm{right}}^{(h)}\gets\) rows
		\(1,3,\ldots,2m_A^{(h)}-1\) of \(\matr{T}^{(h)}\) (odd)
		\State \(\vect{w}_S^{(h)}\gets
		\bigl(\lambda_1^{(h)},\ldots,\lambda_{m_S^{(h)}}^{(h)}\bigr)^{\top}\)
		\State \(\vect{w}_A^{(h)}\gets
		\bigl(\mu_1^{(h)},\ldots,\mu_{m_A^{(h)}}^{(h)}\bigr)^{\top}\)
		\State \Return \(\matr{W}_S^{(h)},\matr{W}_{A,\mathrm{left}}^{(h)},
		\matr{W}_{A,\mathrm{right}}^{(h)},\vect{w}_S^{(h)},\vect{w}_A^{(h)}\)
	\end{algorithmic}
\end{algorithm*}

\begin{algorithm*}[tp]
	\caption{\textsc{DecomposeLayer}: decomposition of all attention heads in a layer}
	\label{alg:decompose-multi-heads}
	\begin{algorithmic}[1]
		\Require \(\WK,\WQ\in\mathbb{R}^{Hd_h\times D}\)
		\Ensure \(\matr{W}_S\in\mathbb{R}^{m_S\times D}\) and
		\(\matr{W}_{A,\mathrm{left}},\matr{W}_{A,\mathrm{right}}
		\in\mathbb{R}^{m_A\times D}\)
		\Ensure Readout weights
		\(\mathcal{W}_{\mathrm{readout}}
		=\bigl((\bar{\vect{w}}_S^{(h)},\bar{\vect{w}}_A^{(h)})\bigr)_{h=1}^{H}\)
		\State Split \(\WK\) by rows into
		\(\WK^{(1)},\ldots,\WK^{(H)}\in\mathbb{R}^{d_h\times D}\)
		\State Split \(\WQ\) by rows into
		\(\WQ^{(1)},\ldots,\WQ^{(H)}\in\mathbb{R}^{d_h\times D}\)
		\For{\(h=1,\ldots,H\)}
			\State
			\(\bigl(\matr{W}_S^{(h)},\matr{W}_{A,\mathrm{left}}^{(h)},
			\matr{W}_{A,\mathrm{right}}^{(h)},\vect{w}_S^{(h)},\vect{w}_A^{(h)}\bigr)
			\gets \Call{DecomposeHead}{\WK^{(h)},\WQ^{(h)}}\)
		\EndFor
		\State \(m_S\gets\sum_{h=1}^{H}m_S^{(h)}\);
		\(m_A\gets\sum_{h=1}^{H}m_A^{(h)}\)
		\State \(\matr{W}_S\gets
		\operatorname{concat}_{\mathrm{rows}}
		\bigl(\matr{W}_S^{(1)},\ldots,\matr{W}_S^{(H)}\bigr)\)
		\State \(\matr{W}_{A,\mathrm{left}}\gets
		\operatorname{concat}_{\mathrm{rows}}
		\bigl(\matr{W}_{A,\mathrm{left}}^{(1)},\ldots,
		\matr{W}_{A,\mathrm{left}}^{(H)}\bigr)\)
		\State \(\matr{W}_{A,\mathrm{right}}\gets
		\operatorname{concat}_{\mathrm{rows}}
		\bigl(\matr{W}_{A,\mathrm{right}}^{(1)},\ldots,
		\matr{W}_{A,\mathrm{right}}^{(H)}\bigr)\)
		\For{\(h=1,\ldots,H\)}
			\State \(\bar{\vect{w}}_S^{(h)}\gets
			\operatorname{concat}\!\left(
			\mathbf{0}_{\sum_{r<h}m_S^{(r)}},
			\vect{w}_S^{(h)},
			\mathbf{0}_{\sum_{r>h}m_S^{(r)}}\right)\in\mathbb{R}^{m_S}\)
			\State \(\bar{\vect{w}}_A^{(h)}\gets
			\operatorname{concat}\!\left(
			\mathbf{0}_{\sum_{r<h}m_A^{(r)}},
			\vect{w}_A^{(h)},
			\mathbf{0}_{\sum_{r>h}m_A^{(r)}}\right)\in\mathbb{R}^{m_A}\)
		\EndFor
		\State \(\mathcal{W}_{\mathrm{readout}}\gets
		\bigl((\bar{\vect{w}}_S^{(h)},\bar{\vect{w}}_A^{(h)})\bigr)_{h=1}^{H}\)
		\State \Return
		\(\matr{W}_S,\matr{W}_{A,\mathrm{left}},\matr{W}_{A,\mathrm{right}},
		\mathcal{W}_{\mathrm{readout}}\)
	\end{algorithmic}
\end{algorithm*}

\begin{algorithm*}[tp]
	\caption{\textsc{RelationalEmbeddingLayer}: forward pass}
	\label{alg:relational-embedding-layer}
	\begin{algorithmic}[1]
		\Require Layer state
		\(\matr{W}_S\in\mathbb{R}^{m_S\times D}\) and
		\(\matr{W}_{A,\mathrm{left}},\matr{W}_{A,\mathrm{right}}
		\in\mathbb{R}^{m_A\times D}\)
		\Require Input \(\matr{X}\in\mathbb{R}^{N\times D}\)
		\Ensure \(\matr{Z}_S\in\mathbb{R}^{N\times N\times m_S}\) and
		\(\matr{Z}_A\in\mathbb{R}^{N\times N\times m_A}\)
		\Statex \textbf{Notation:}
		\(\bigl[\matr{B}_k\bigr]_{k=1}^{m}\) stacks the matrices \(\{\matr{B}_k\}_{k=1}^{m}\)
		along the third dimension
		\State \(\dot{\matr{X}}_S\gets \matr{X}\matr{W}_S^\top
		\in\mathbb{R}^{N\times m_S}\)
		\State \(\dot{\matr{X}}_{A,\mathrm{left}}
		\gets \matr{X}\matr{W}_{A,\mathrm{left}}^\top
		\in\mathbb{R}^{N\times m_A}\)
		\State \(\dot{\matr{X}}_{A,\mathrm{right}}
		\gets \matr{X}\matr{W}_{A,\mathrm{right}}^\top
		\in\mathbb{R}^{N\times m_A}\)
		\State Form all symmetric outer products in parallel:
		\Statex \hspace{\algorithmicindent}
		\(\matr{Z}_S\gets
		\left[
		(\dot{\matr{X}}_S)_{:,k}(\dot{\matr{X}}_S)_{:,k}^{\top}
		\right]_{k=1}^{m_S}
		\in\mathbb{R}^{N\times N\times m_S}\)
		\State Form all left-right outer products in parallel:
		\Statex \hspace{\algorithmicindent}
		\(\matr{N}\gets
		\left[
		(\dot{\matr{X}}_{A,\mathrm{left}})_{:,k}
		(\dot{\matr{X}}_{A,\mathrm{right}})_{:,k}^{\top}
		\right]_{k=1}^{m_A}
		\in\mathbb{R}^{N\times N\times m_A}\)
		\State \(\matr{Z}_A\gets \matr{N}-\bigl[\matr{N}_{:, :,k}^{\top}\bigr]_{k=1}^{m_A}\)
		\State \Return \(\matr{Z}_S,\matr{Z}_A\)
	\end{algorithmic}
\end{algorithm*}

\noindent For \(\matr{Z}\in\mathbb{R}^{N\times N\times m}\) and \(\vect{w}\in\mathbb{R}^{m}\),
denote contraction along the third dimension by
\[
\matr{Z}\odot \vect{w}
:=
\sum_{k=1}^{m}w_k\matr{Z}_{:,:,k}
\in\mathbb{R}^{N\times N}.
\]

\begin{proof}
Fix a transformer layer and a head \(h\). Let
\(\matr{X}\in\mathbb{R}^{N\times D}\) be the input tokens to multi-head attention, and let
\[
\WK^{(h)},\WQ^{(h)}\in\mathbb{R}^{d_h\times D}
\]
be the key and query projection matrices, respectively, for head \(h\).
The bias-free interaction matrix is
\[
\begin{aligned}
L_{\mathrm{bf}}^{(h)}
&:=
\matr{X}\WQ^{(h)\top}\WK^{(h)}\matr{X}^\top\\
&=
\matr{X}\WQK^{(h)}\matr{X}^\top\\
&=
\matr{X}\left(
\frac{\WQK^{(h)}+\WQK^{(h)\top}}{2}
+
\frac{\WQK^{(h)}-\WQK^{(h)\top}}{2}
\right)\matr{X}^\top\\
&=
\matr{X}\Ssym^{(h)}\matr{X}^\top+\matr{X}\Askew^{(h)}\matr{X}^\top,
\end{aligned}
\]
where \(\Ssym^{(h)}\) is symmetric and \(\Askew^{(h)}\) is skew-symmetric.

The reduced eigendecomposition computed in Algorithm~\ref{alg:decompose-head} is
\[
\begin{gathered}
\Ssym^{(h)}
=
\matr{P}^{(h)\top}\Lambda^{(h)}\matr{P}^{(h)},
\\
\matr{P}^{(h)}\in\mathbb{R}^{m_S^{(h)} \times D},
\\
m_S^{(h)}=\rank\bigl(\Ssym^{(h)}\bigr),
\end{gathered}
\]
and
\[
\Lambda^{(h)}
=
\operatorname{diag}\bigl(
\lambda_1^{(h)},\ldots,\lambda_{m_S^{(h)}}^{(h)}
\bigr).
\]
Only nonzero eigenvalues and their corresponding eigenvectors are
retained. Since \(\Ssym^{(h)}\) is symmetric, its eigenvalues are real and
the rows of \(\matr{P}^{(h)}\) are orthonormal.

The reduced canonical form of the skew-symmetric component is
\[
\begin{gathered}
\Askew^{(h)}
=
\matr{T}^{(h)\top}\Sigma^{(h)}\matr{T}^{(h)},
\\
\matr{T}^{(h)}\in\mathbb{R}^{2m_A^{(h)}\times D},
\\
m_A^{(h)}=\frac{\rank\bigl(\Askew^{(h)}\bigr)}{2},
\end{gathered}
\]
where the rows of \(\matr{T}^{(h)}\) are orthonormal and
\[
\begin{gathered}
\Sigma^{(h)}
=
\operatorname{blockdiag}\bigl(
\mu_1^{(h)}J,\ldots,\mu_{m_A^{(h)}}^{(h)}J
\bigr),
\\
J=
\begin{pmatrix}
0&1\\
-1&0
\end{pmatrix}.
\end{gathered}
\]
Only nonzero canonical blocks and their corresponding pairs of basis
vectors are retained. The rank of \(\Askew^{(h)}\) is even because
\(\Askew^{(h)}\) is skew-symmetric.

Using zero-based row indices, let
\[
\begin{aligned}
\matr{U}^{(h)}
&:=
\matr{T}^{(h)}_{\{0,2,\ldots,2m_A^{(h)}-2\},:}
\in\mathbb{R}^{m_A^{(h)}\times D},\\
\matr{V}^{(h)}
&:=
\matr{T}^{(h)}_{\{1,3,\ldots,2m_A^{(h)}-1\},:}
\in\mathbb{R}^{m_A^{(h)}\times D},
\end{aligned}
\]
and set
\[
\widehat{\Sigma}^{(h)}
:=
\operatorname{diag}\bigl(
\mu_1^{(h)},\ldots,\mu_{m_A^{(h)}}^{(h)}
\bigr).
\]
Then the matrix canonical form gives
\[
\begin{aligned}
\Askew^{(h)}
&=
\matr{U}^{(h)\top}\widehat{\Sigma}^{(h)}\matr{V}^{(h)}\\
&\quad-
\matr{V}^{(h)\top}\widehat{\Sigma}^{(h)}\matr{U}^{(h)}\\
&=
\matr{U}^{(h)\top}\widehat{\Sigma}^{(h)}\matr{V}^{(h)}\\
&\quad-
\left(
\matr{U}^{(h)\top}\widehat{\Sigma}^{(h)}\matr{V}^{(h)}
\right)^\top.
\end{aligned}
\]
Substituting these decompositions into the interaction matrix yields
\[
\begin{aligned}
	L_{\mathrm{bf}}^{(h)}
	&=
	\matr{X}\matr{P}^{(h)\top}\Lambda^{(h)}\matr{P}^{(h)}\matr{X}^\top\\
	&\quad
	+
	\matr{X}\matr{U}^{(h)\top}\widehat{\Sigma}^{(h)}\matr{V}^{(h)}\matr{X}^\top\\
	&\quad-
	\left(
	\matr{X}\matr{U}^{(h)\top}\widehat{\Sigma}^{(h)}\matr{V}^{(h)}\matr{X}^\top
	\right)^\top.
\end{aligned}
\]

Algorithm~\ref{alg:decompose-head} sets
\[
\begin{gathered}
\matr{W}_S^{(h)}=\matr{P}^{(h)},
\\
\matr{W}_{A,\mathrm{left}}^{(h)}=\matr{U}^{(h)},
\\
\matr{W}_{A,\mathrm{right}}^{(h)}=\matr{V}^{(h)},\\
\vect{w}_S^{(h)}
=
\bigl(
\lambda_1^{(h)},\ldots,\lambda_{m_S^{(h)}}^{(h)}
\bigr)^\top,
\\
\vect{w}_A^{(h)}
=
\bigl(
\mu_1^{(h)},\ldots,\mu_{m_A^{(h)}}^{(h)}
\bigr)^\top.
\end{gathered}
\]
Define the head-specific projected matrices
\[
\begin{aligned}
\dot{\matr{X}}_S^{(h)}
&:=\matr{X}\matr{W}_S^{(h)\top},\\
\dot{\matr{X}}_{A,\mathrm{left}}^{(h)}
&:=\matr{X}\matr{W}_{A,\mathrm{left}}^{(h)\top},\\
\dot{\matr{X}}_{A,\mathrm{right}}^{(h)}
&:=\matr{X}\matr{W}_{A,\mathrm{right}}^{(h)\top}.
\end{aligned}
\]
Then
\[
\begin{aligned}
	L_{\mathrm{bf}}^{(h)}
	&=
	\dot{\matr{X}}_S^{(h)}
	\Lambda^{(h)}
	\dot{\matr{X}}_S^{(h)\top}\\
	&\quad+
	\dot{\matr{X}}_{A,\mathrm{left}}^{(h)}
	\widehat{\Sigma}^{(h)}
	\dot{\matr{X}}_{A,\mathrm{right}}^{(h)\top}\\
	&\quad-
	\left(
	\dot{\matr{X}}_{A,\mathrm{left}}^{(h)}
	\widehat{\Sigma}^{(h)}
	\dot{\matr{X}}_{A,\mathrm{right}}^{(h)\top}
	\right)^\top.\\
\end{aligned}
\]

Using the stacked notation of
Algorithm~\ref{alg:relational-embedding-layer}, let
\[
\begin{aligned}
\matr{Z}_S^{(h)}
&:=
\left[
(\dot{\matr{X}}_S^{(h)})_{:,k}
(\dot{\matr{X}}_S^{(h)})_{:,k}^{\top}
\right]_{k=1}^{m_S^{(h)}},\\
\matr{N}^{(h)}
&:=
\left[
(\dot{\matr{X}}_{A,\mathrm{left}}^{(h)})_{:,k}
(\dot{\matr{X}}_{A,\mathrm{right}}^{(h)})_{:,k}^{\top}
\right]_{k=1}^{m_A^{(h)}},\\
\matr{Z}_A^{(h)}
&:=\matr{N}^{(h)}-\left[(\matr{N}^{(h)}_{:,:,k})^\top\right]_{k=1}^{m_A^{(h)}}.
\end{aligned}
\]
Then
\[
\begin{aligned}
L_{\mathrm{bf}}^{(h)}
&=
\matr{Z}_S^{(h)}\odot \vect{w}_S^{(h)}
+
\matr{Z}_A^{(h)}\odot \vect{w}_A^{(h)}.
\end{aligned}
\]

For multiple heads, Algorithm~\ref{alg:decompose-multi-heads} and
Algorithm~\ref{alg:relational-embedding-layer} give
\[
\begin{gathered}
\matr{Z}_S
=
\operatorname{concat}_3\bigl(
\matr{Z}_S^{(1)},\ldots,\matr{Z}_S^{(H)}
\bigr),
\\
\matr{Z}_A
=
\operatorname{concat}_3\bigl(
\matr{Z}_A^{(1)},\ldots,\matr{Z}_A^{(H)}
\bigr).
\end{gathered}
\]
Here, \(\operatorname{concat}_3\) denotes concatenation along the third
dimension.
The coordinates of
\(\bar{\vect{w}}_S^{(h)}\in\mathbb{R}^{m_S}\) and
\(\bar{\vect{w}}_A^{(h)}\in\mathbb{R}^{m_A}\) associated with operations
that do not originate from head \(h\) are zero. Consequently,
\[
\boxed{
L_{\mathrm{bf}}^{(h)}
=
\matr{Z}_S\odot\bar{\vect{w}}_S^{(h)}
+
\matr{Z}_A\odot\bar{\vect{w}}_A^{(h)}.
}
\]
\end{proof}

\noindent\textbf{Fast method.}

\begin{algorithm*}[tp]
	\caption{\textsc{FastDecomposeHead}: QR-reduced decomposition of a single attention head}
	\label{alg:fast-decompose-head}
	\begin{algorithmic}[1]
		\Require \(\WK^{(h)},\WQ^{(h)}\in\mathbb{R}^{d_h\times D}\) with \(D\geq 2d_h\)
		\Ensure \(\matr{W}_S^{(h)}\in\mathbb{R}^{m_S^{(h)}\times D}\) and
		\(\matr{W}_{A,\mathrm{left}}^{(h)},\matr{W}_{A,\mathrm{right}}^{(h)}
		\in\mathbb{R}^{m_A^{(h)}\times D}\)
		\Ensure \(\vect{w}_S^{(h)}\in\mathbb{R}^{m_S^{(h)}}\) and
		\(\vect{w}_A^{(h)}\in\mathbb{R}^{m_A^{(h)}}\)
		\State \(\matr{W}_{K\parallel Q}^{(h)\top}\gets
		\left[\WK^{(h)\top}\;\;\WQ^{(h)\top}\right]
		\in\mathbb{R}^{D\times 2d_h}\)
		\State \(\bigl(\matr{B}^{(h)},\widetilde{\matr{W}}_{K\parallel Q}^{(h)\top}\bigr)
		\gets\Call{ReducedQR}{\matr{W}_{K\parallel Q}^{(h)\top}}\)
		\Statex \hspace{\algorithmicindent}
		\(\matr{W}_{K\parallel Q}^{(h)\top}
		=\matr{B}^{(h)}\widetilde{\matr{W}}_{K\parallel Q}^{(h)\top}\), where
		\(\matr{B}^{(h)}\in\mathbb{R}^{D\times 2d_h}\) has orthonormal columns
		\Statex \hspace{\algorithmicindent}
		and \(\widetilde{\matr{W}}_{K\parallel Q}^{(h)\top}
		\in\mathbb{R}^{2d_h\times 2d_h}\) is upper triangular
		\State Partition
		\(\widetilde{\matr{W}}_{K\parallel Q}^{(h)\top}
		=\left[\widetilde{\matr{W}}_K^{(h)\top}\;\;
		\widetilde{\matr{W}}_Q^{(h)\top}\right]\), where
		\(\widetilde{\matr{W}}_K^{(h)},\widetilde{\matr{W}}_Q^{(h)}
		\in\mathbb{R}^{d_h\times 2d_h}\)
		\State
		\(\bigl(\widetilde{\matr{W}}_S^{(h)},
		\widetilde{\matr{W}}_{A,\mathrm{left}}^{(h)},
		\widetilde{\matr{W}}_{A,\mathrm{right}}^{(h)},
		\vect{w}_S^{(h)},\vect{w}_A^{(h)}\bigr)
		\gets\Call{DecomposeHead}{
		\widetilde{\matr{W}}_K^{(h)},\widetilde{\matr{W}}_Q^{(h)}}\)
		\State \(\matr{W}_S^{(h)\top}\gets
		\matr{B}^{(h)}\widetilde{\matr{W}}_S^{(h)\top}\)
		\State \(\matr{W}_{A,\mathrm{left}}^{(h)\top}\gets
		\matr{B}^{(h)}\widetilde{\matr{W}}_{A,\mathrm{left}}^{(h)\top}\)
		\State \(\matr{W}_{A,\mathrm{right}}^{(h)\top}\gets
		\matr{B}^{(h)}\widetilde{\matr{W}}_{A,\mathrm{right}}^{(h)\top}\)
		\State \Return \(\matr{W}_S^{(h)},\matr{W}_{A,\mathrm{left}}^{(h)},
		\matr{W}_{A,\mathrm{right}}^{(h)},\vect{w}_S^{(h)},\vect{w}_A^{(h)}\)
	\end{algorithmic}
\end{algorithm*}

\begin{proof}
Fix a transformer layer, head \(h\), and input
\(\matr{X}\in\mathbb{R}^{N\times D}\) as in the base-method proof, with \(D\geq 2d_h\). The reduced QR decomposition in Algorithm~\ref{alg:fast-decompose-head} gives
\[
\begin{gathered}
\matr{W}_{K\parallel Q}^{(h)\top}
=
\matr{B}^{(h)}\widetilde{\matr{W}}_{K\parallel Q}^{(h)\top},
\\
\widetilde{\matr{W}}_{K\parallel Q}^{(h)\top}
=
\left[
\widetilde{\matr{W}}_K^{(h)\top}\;\;
\widetilde{\matr{W}}_Q^{(h)\top}
\right].
\end{gathered}
\]
Consequently,
\[
\WK^{(h)\top}
=
\matr{B}^{(h)}\widetilde{\matr{W}}_K^{(h)\top},
\qquad
\WQ^{(h)\top}
=
\matr{B}^{(h)}\widetilde{\matr{W}}_Q^{(h)\top}.
\]

Substituting these identities into the bias-free interaction matrix
yields
\[
\begin{aligned}
L_{\mathrm{bf}}^{(h)}
&=
\matr{X}\WQ^{(h)\top}\WK^{(h)}\matr{X}^\top\\
&=
\matr{X}\matr{B}^{(h)}
\widetilde{\matr{W}}_Q^{(h)\top}
\widetilde{\matr{W}}_K^{(h)}
\matr{B}^{(h)\top}\matr{X}^\top.
\end{aligned}
\]
Under the substitution \(\widetilde{\matr{X}}^{(h)} := \matr{X}\matr{B}^{(h)} \in\mathbb{R}^{N\times 2d_h}\), we get
\[
L_{\mathrm{bf}}^{(h)}
=
\widetilde{\matr{X}}^{(h)}
\widetilde{\matr{W}}_Q^{(h)\top}
\widetilde{\matr{W}}_K^{(h)}
\widetilde{\matr{X}}^{(h)\top}.
\]
Apply the Base Method to this modified problem. Algorithm~\ref{alg:decompose-head}, on input \(\widetilde{\matr{W}}_K^{(h)}, \widetilde{\matr{W}}_Q^{(h)} \in \mathbb{R}^{d_h \times 2d_h}\),
returns
\[
\begin{gathered}
\widetilde{\matr{W}}_S^{(h)} \in \mathbb{R}^{m_S^{(h)} \times 2d_h},
\\
\widetilde{\matr{W}}_{A,\mathrm{left}}^{(h)},
\widetilde{\matr{W}}_{A,\mathrm{right}}^{(h)} \in \mathbb{R}^{m_A^{(h)} \times 2d_h},
\\
\vect{w}_S^{(h)} \in \mathbb{R}^{m_S^{(h)}},
\\
\vect{w}_A^{(h)} \in \mathbb{R}^{m_A^{(h)}}.
\end{gathered}
\]
Continuing with the Base Method, we obtain an exact decomposition of the QK interaction matrix
\[
\begin{aligned}
	\matr{Z}_S^{(h)}
	&:=
	\left[
	(\dot{\widetilde{\matr{X}}}_S^{(h)})_{:,k}
	(\dot{\widetilde{\matr{X}}}_S^{(h)})_{:,k}^{\top}
	\right]_{k=1}^{m_S^{(h)}},\\
	\matr{N}^{(h)}
	&:=
	\left[
	(\dot{\widetilde{\matr{X}}}_{A,\mathrm{left}}^{(h)})_{:,k}
	(\dot{\widetilde{\matr{X}}}_{A,\mathrm{right}}^{(h)})_{:,k}^{\top}
	\right]_{k=1}^{m_A^{(h)}},\\
	\matr{Z}_A^{(h)}
	&:=\matr{N}^{(h)}-\left[(\matr{N}^{(h)}_{:,:,k})^\top\right]_{k=1}^{m_A^{(h)}},\\
	L_{\mathrm{bf}}^{(h)}
	&=
	\matr{Z}_S^{(h)}\odot \vect{w}_S^{(h)}
	+
	\matr{Z}_A^{(h)}\odot \vect{w}_A^{(h)}.
\end{aligned}
\]

Consider now the Fast Method. Algorithm~\ref{alg:fast-decompose-head} returns
\[
\begin{gathered}
\matr{W}_S^{(h)\top}
:=
\matr{B}^{(h)}\widetilde{\matr{W}}_S^{(h)\top},
\\
\matr{W}_{A,\mathrm{left}}^{(h)\top}
:=
\matr{B}^{(h)}\widetilde{\matr{W}}_{A,\mathrm{left}}^{(h)\top},
\\
\matr{W}_{A,\mathrm{right}}^{(h)\top}
:=
\matr{B}^{(h)}\widetilde{\matr{W}}_{A,\mathrm{right}}^{(h)\top}.
\end{gathered}
\]
The following steps are the same as in the Base Method. Because
\[
\begin{aligned}
	\dot{\matr{X}}_{S}^{(h)}
	&=
	\matr{X}\matr{W}_{S}^{(h)\top}\\
	&=
	\matr{X}\matr{B}^{(h)}\widetilde{\matr{W}}_{S}^{(h)\top}\\
	&=
	\widetilde{\matr{X}}^{(h)}\widetilde{\matr{W}}_{S}^{(h)\top}\\
	&=
	\dot{\widetilde{\matr{X}}}_{S}^{(h)},\\
	\dot{\matr{X}}_{A,\mathrm{left}}^{(h)}
	&=
	\matr{X}\matr{W}_{A,\mathrm{left}}^{(h)\top}\\
	&=
	\matr{X}\matr{B}^{(h)}\widetilde{\matr{W}}_{A,\mathrm{left}}^{(h)\top}\\
	&=
	\widetilde{\matr{X}}^{(h)}\widetilde{\matr{W}}_{A,\mathrm{left}}^{(h)\top}\\
	&=
	\dot{\widetilde{\matr{X}}}_{A,\mathrm{left}}^{(h)},\\
	\dot{\matr{X}}_{A,\mathrm{right}}^{(h)}
	&=
	\matr{X}\matr{W}_{A,\mathrm{right}}^{(h)\top}\\
	&=
	\matr{X}\matr{B}^{(h)}\widetilde{\matr{W}}_{A,\mathrm{right}}^{(h)\top}\\
	&=
	\widetilde{\matr{X}}^{(h)}\widetilde{\matr{W}}_{A,\mathrm{right}}^{(h)\top}\\
	&=
	\dot{\widetilde{\matr{X}}}_{A,\mathrm{right}}^{(h)},
\end{aligned}
\]
the Fast Method yields the same exact decomposition of the QK interaction matrix we obtained by applying the Base Method to the modified problem.
\end{proof}  %

\section{Software and Model Checkpoints}
\label{sec:supp:algorithms}

We distribute the \texttt{attention-ops} package via PyPI. It provides a common Python API for decomposing vision transformers with \method and SVD. Its standard checkpoint format lets
researchers save, share, and reload the same decomposed models to reproduce,
compare, and extend analyses across studies. The package also supports
inspecting operation responses and ranking images by their participation in
individual operations.

\Cref{tab:supp:checkpoints} lists the pretrained checkpoints. The input
resolution is \(\SuppImageHeight\times\SuppImageWidth\) pixels for all
models, except on CLEVR, where it is
\(\SuppClevrHeight\times\SuppClevrWidth\) pixels (height \(\times\) width).

\begin{table*}[tp]
\centering\small
\setlength{\tabcolsep}{5pt}
\renewcommand{\arraystretch}{1.12}
\caption{\textbf{Pretrained vision transformer checkpoints.} Model identifiers follow the manuscript. Patch dimensions are in pixels.}
\label{tab:supp:checkpoints}
\begin{tabular}{@{}llr@{}}
\toprule
Model & \texttt{timm} identifier & Patch size \\
\midrule
ViT-B & \texttt{\detokenize{vit_base_patch16_224.orig_in21k}} & $16\times16$ \\
ViT-L & \texttt{\detokenize{vit_large_patch16_224.orig_in21k}} & $16\times16$ \\
ViT-H & \texttt{\detokenize{vit_huge_patch14_224.orig_in21k}} & $14\times14$ \\
\addlinespace[3pt]\cmidrule(lr){1-3}\addlinespace[1pt]
MAE-B & \texttt{\detokenize{vit_base_patch16_224.mae}} & $16\times16$ \\
MAE-L & \texttt{\detokenize{vit_large_patch16_224.mae}} & $16\times16$ \\
MAE-H & \texttt{\detokenize{vit_huge_patch14_224.mae}} & $14\times14$ \\
\addlinespace[3pt]\cmidrule(lr){1-3}\addlinespace[1pt]
DINOv2-B & \texttt{\detokenize{vit_base_patch14_dinov2.lvd142m}} & $14\times14$ \\
DINOv2-L & \texttt{\detokenize{vit_large_patch14_dinov2.lvd142m}} & $14\times14$ \\
\addlinespace[3pt]\cmidrule(lr){1-3}\addlinespace[1pt]
I-JEPA-H & \texttt{\detokenize{vit_huge_patch14_gap_224.in22k_ijepa}} & $14\times14$ \\
\addlinespace[3pt]\cmidrule(lr){1-3}\addlinespace[1pt]
CLIP-B & \texttt{\detokenize{vit_base_patch16_clip_224.laion2b}} & $16\times16$ \\
CLIP-L & \texttt{\detokenize{vit_large_patch14_clip_224.laion2b}} & $14\times14$ \\
CLIP-H & \texttt{\detokenize{vit_huge_patch14_clip_224.laion2b}} & $14\times14$ \\
\addlinespace[3pt]\cmidrule(lr){1-3}\addlinespace[1pt]
SigLIP 2-B & \texttt{\detokenize{vit_base_patch16_siglip_224.v2_webli}} & $16\times16$ \\
SigLIP 2-L & \texttt{\detokenize{vit_large_patch16_siglip_256.v2_webli}} & $16\times16$ \\
\bottomrule
\end{tabular}
\end{table*}

\section{Symmetric and Directional Relations}
\label{sec:supp:relations}

The CLEVR experiment in the main paper tests whether the sign of a single operation can predict a relation between two objects without training a classifier or updating the backbone.
Here we also test whether this sign can predict where one image patch lies relative to another (left or right, above or below) in PASCAL VOC images.
In both experiments, selection and evaluation use separate images,
and SVD modes undergo the same selection procedure as \method operations.

\subsection{CLEVR Experimental Protocol}
\label{sec:supp:relations:protocol}

We resize each CLEVR image~\cite{johnson2017clevr} to
\(\SuppClevrHeight\times\SuppClevrWidth\) pixels using bicubic interpolation.
We scale the annotated object centers into the resized image and associate
each object with the patch containing its center. At each attention layer,
we collect the input representations of these patches. We consider every
unordered pair of objects in distinct patches and sample one query--key
order per pair with random seed \(42\). With \(16\)-pixel patches, this
yields approximately \SuppClevrTrainPairs{} training pairs and
\SuppClevrValPairs{} validation pairs. We exclude equal-size pairs from the
\emph{larger than} task. Labels for \emph{right of} and \emph{in front of}
come from the scene relationship annotations.

For each model and relation, we independently select a line operation, a
plane operation, and an SVD mode from all layers and heads. Each candidate's
response sign is its binary prediction; zero responses are assigned a sign
with random seed \(53\). We choose the candidate and sign-to-label assignment
that maximize balanced accuracy on the official training split, then keep
both fixed for evaluation on the official validation split. Balanced
accuracy is the mean recall of the positive and negative classes, so it
gives both classes equal weight despite differences in relation prevalence.

\subsection{Dense Spatial Relations on PASCAL VOC}
\label{sec:experiments:spatial}

A spatial predictor must change its decision boundary
with the reference patch. For example, when predicting left versus right, the decision boundary should be a vertical line through the reference patch.
We evaluate this behavior on the PASCAL
VOC~\cite{everingham2010pascal} dataset.

\paragraph{Selection and evaluation.}
Each patch in a \(\SuppImageHeight\times\SuppImageWidth\) image can serve as
a reference for predicting whether other patches lie to its left or right,
or above or below it. For each axis, we omit patches on the reference
column or row and restrict references to interior coordinates so that both
sides are present. For each backbone and axis, we select a plane operation
and an SVD mode, each with its own polarity, by maximizing balanced accuracy
averaged over valid references and the \SuppVocSelectionImages{} selection
images. We keep these choices fixed for evaluation on
\SuppVocTestingImages{} held-out images.

\paragraph{Normalized boundary error.}
For each held-out image and reference, we fit a straight boundary to the
predicted sign mask by scoring every candidate column or row. The fit
maximizes the mean intersection over union of the two sides, omitting
patches on both the reference and candidate boundaries. We average the
candidate coordinates when the best scores tie. Let \(\mathcal{Q}\) be the
valid reference patches for the given axis, \(b_q\) the true boundary
coordinate at reference \(q\), \(\widehat b_q\) the fitted coordinate, and
\(\overline b\) the mean true coordinate over \(\mathcal{Q}\). For each image,
we compute
\begin{equation}
\mathrm{NMSE}
  = \frac{\sum_{q\in\mathcal{Q}}(\widehat b_q-b_q)^2}
         {\sum_{q\in\mathcal{Q}}(\overline b-b_q)^2}.
\label{eq:supp:voc-nmse}
\end{equation}
We average these normalized mean squared errors over held-out images.
An error of zero indicates perfect boundary tracking; an error of one
matches a fixed boundary at the mean reference coordinate.

\begin{figure*}[t]
  \centering
  \includegraphics[width=.80\linewidth]{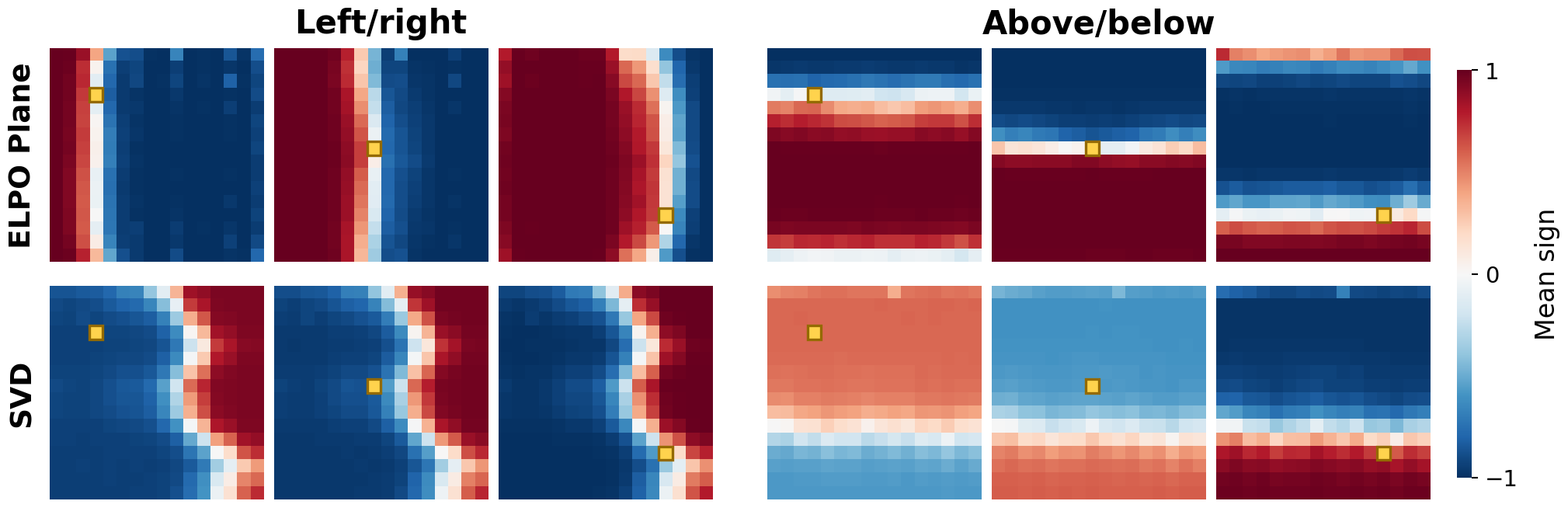}
  \caption{\textbf{Plane operations track a moving spatial reference.}
  Mean signed predictions for left--right and above--below relations in
  DINOv2-B, averaged over held-out PASCAL VOC images. Yellow squares mark
  three reference patches. For each axis, the selected plane or SVD mode
  and its polarity are fixed across all reference locations and images.
  The plane's boundary follows the reference; the SVD mode's boundary
  remains nearly stationary.}
  \label{fig:supp:voc-signs}
\end{figure*}

\paragraph{Tracking the reference patch.}
Averaged equally over backbones and axes, \method greatly outperforms SVD modes, with a boundary NMSE of \SuppVocElpoNmse{} compared to \SuppVocSvdNmse{} for SVD: this is a \SuppVocReduction\% reduction in mean error, with lower error for planes in all
\SuppVocCount{} backbone--axis comparisons (\cref{tab:supp:voc-results}).
\Cref{fig:supp:voc-signs} illustrates the distinction in DINOv2-B: the
plane's boundary moves with the reference along both axes, whereas the SVD
boundary remains nearly fixed in the averaged maps. This behavior is
consistent with the separable form of an SVD mode,
\((\vect{u}^{\top}\vect{x})(\vect{v}^{\top}\vect{y})\): changing the reference
\(\vect{x}\) can rescale or reverse the key-side sign pattern, but cannot
translate its boundary within an image.

\subsection{Relation Prediction Results by Model}
\label{sec:supp:relations:results}

The complete CLEVR results separate symmetric (\cref{tab:supp:clevr-results}) and directional (\cref{tab:supp:clevr-directional}) relations,
retaining both operation types to show their complementary behavior.
The exchange-compatible operation is a line for symmetric relations and a
plane for directional relations; the other operation type provides a
control. Lines outperform SVD in \SuppClevrSymmetricWins{} of
\SuppClevrSymmetricCount{} model--relation comparisons, with mean balanced
accuracy of \SuppClevrSymmetricElpo\% versus \SuppClevrSymmetricSvd\%.
Planes outperform SVD in all \SuppClevrDirectionalCount{} directional
comparisons, reaching \SuppClevrDirectionalElpo\% versus
\SuppClevrDirectionalSvd\%.

\begin{table*}[tp]
\centering\small
\setlength{\tabcolsep}{2.5pt}
\renewcommand{\arraystretch}{1.00}
\caption{\textbf{CLEVR symmetric relation prediction.} Held-out balanced accuracy (\%). Line and Plane denote ELPO operations; SVD denotes a singular mode. Each candidate and its polarity are selected on the training split. Bold compares SVD with the exchange-compatible ELPO operation: lines for symmetric relations and planes for directional relations. The other ELPO operation is retained as a control. Means give equal weight to each backbone.}
\label{tab:supp:clevr-results}
\begin{tabular}{@{}l@{\hspace{9pt}}rrr@{\hspace{9pt}}rrr@{\hspace{9pt}}rrr@{\hspace{9pt}}rrr@{}}
\toprule
 & \multicolumn{3}{c}{Same color} & \multicolumn{3}{c}{Same shape} & \multicolumn{3}{c}{Same material} & \multicolumn{3}{c}{Same size} \\
\cmidrule(lr){2-4}\cmidrule(lr){5-7}\cmidrule(lr){8-10}\cmidrule(lr){11-13}
Model & Line & Plane & SVD & Line & Plane & SVD & Line & Plane & SVD & Line & Plane & SVD \\
\midrule
ViT-B & \textbf{74.41} & 50.17 & 72.19 & \textbf{71.11} & 50.05 & 63.20 & \textbf{72.53} & 49.94 & 64.74 & \textbf{70.36} & 49.96 & 62.34 \\
ViT-L & \textbf{74.42} & 49.77 & 73.50 & \textbf{72.91} & 49.93 & 66.73 & \textbf{75.77} & 49.86 & 68.73 & \textbf{83.47} & 50.04 & 70.93 \\
ViT-H & \textbf{74.35} & 50.14 & 73.69 & \textbf{69.71} & 50.09 & 64.75 & \textbf{68.42} & 49.86 & 65.03 & \textbf{71.17} & 49.90 & 64.31 \\
\addlinespace[3pt]\cmidrule(lr){1-13}\addlinespace[1pt]
MAE-B & \textbf{75.29} & 49.98 & 72.69 & \textbf{73.29} & 49.83 & 65.71 & \textbf{64.32} & 50.10 & 62.71 & \textbf{82.37} & 49.96 & 66.32 \\
MAE-L & \textbf{74.72} & 49.85 & 73.20 & \textbf{73.31} & 49.83 & 70.50 & \textbf{71.35} & 49.86 & 65.58 & \textbf{77.56} & 49.95 & 77.07 \\
MAE-H & \textbf{74.88} & 49.89 & 74.08 & \textbf{77.54} & 49.92 & 67.00 & \textbf{73.28} & 50.06 & 67.75 & \textbf{84.64} & 49.92 & 81.47 \\
\addlinespace[3pt]\cmidrule(lr){1-13}\addlinespace[1pt]
DINOv2-B & \textbf{73.77} & 49.90 & 73.48 & \textbf{74.20} & 50.10 & 66.30 & \textbf{79.35} & 50.08 & 73.47 & \textbf{71.56} & 49.98 & 66.42 \\
DINOv2-L & \textbf{74.03} & 49.88 & 73.83 & \textbf{76.59} & 49.99 & 72.25 & 86.18 & 49.96 & \textbf{88.66} & \textbf{74.11} & 49.94 & 67.10 \\
\addlinespace[3pt]\cmidrule(lr){1-13}\addlinespace[1pt]
I-JEPA-H & \textbf{74.13} & 49.86 & 73.96 & \textbf{69.43} & 49.86 & 67.95 & \textbf{67.11} & 49.84 & 62.94 & 77.58 & 49.92 & \textbf{79.04} \\
\addlinespace[3pt]\cmidrule(lr){1-13}\addlinespace[1pt]
CLIP-B & \textbf{74.29} & 50.18 & 73.36 & \textbf{70.83} & 50.11 & 68.83 & \textbf{73.10} & 49.95 & 67.77 & \textbf{71.70} & 49.96 & 59.50 \\
CLIP-L & \textbf{73.10} & 50.12 & 73.05 & \textbf{75.35} & 49.84 & 65.61 & \textbf{80.78} & 49.96 & 67.76 & \textbf{65.17} & 50.00 & 61.92 \\
CLIP-H & \textbf{74.60} & 49.96 & 74.42 & \textbf{75.29} & 49.94 & 70.39 & \textbf{80.09} & 49.93 & 73.02 & \textbf{68.78} & 49.85 & 62.62 \\
\addlinespace[3pt]\cmidrule(lr){1-13}\addlinespace[1pt]
SigLIP 2-B & \textbf{74.33} & 50.07 & 73.98 & \textbf{74.72} & 49.98 & 69.87 & \textbf{81.11} & 50.13 & 70.14 & \textbf{66.93} & 50.06 & 64.43 \\
SigLIP 2-L & \textbf{74.03} & 50.15 & 73.91 & \textbf{76.97} & 49.95 & 75.47 & \textbf{87.13} & 49.88 & 72.47 & \textbf{70.66} & 50.05 & 67.41 \\
\midrule
Mean & \textbf{74.31} & 50.00 & 73.53 & \textbf{73.66} & 49.96 & 68.18 & \textbf{75.75} & 49.96 & 69.34 & \textbf{74.00} & 49.96 & 67.92 \\
\bottomrule
\end{tabular}
\end{table*}

\begin{table*}[tp]
\centering\small
\setlength{\tabcolsep}{5pt}
\renewcommand{\arraystretch}{1.00}
\caption{\textbf{CLEVR directional relation prediction.} Held-out balanced accuracy (\%). Line and Plane denote ELPO operations; SVD denotes a singular mode. Each candidate and its polarity are selected on the training split. Bold compares SVD with the exchange-compatible ELPO operation: lines for symmetric relations and planes for directional relations. The other ELPO operation is retained as a control. Means give equal weight to each backbone.}
\label{tab:supp:clevr-directional}
\begin{tabular}{@{}l@{\hspace{9pt}}rrr@{\hspace{9pt}}rrr@{\hspace{9pt}}rrr@{}}
\toprule
 & \multicolumn{3}{c}{Larger than} & \multicolumn{3}{c}{Right of} & \multicolumn{3}{c}{In front of} \\
\cmidrule(lr){2-4}\cmidrule(lr){5-7}\cmidrule(lr){8-10}
Model & Line & Plane & SVD & Line & Plane & SVD & Line & Plane & SVD \\
\midrule
ViT-B & 50.08 & \textbf{93.11} & 78.41 & 50.18 & \textbf{90.24} & 68.33 & 50.01 & \textbf{90.76} & 72.01 \\
ViT-L & 49.89 & \textbf{92.27} & 84.86 & 49.99 & \textbf{88.60} & 70.63 & 49.94 & \textbf{90.70} & 73.45 \\
ViT-H & 49.69 & \textbf{87.99} & 76.47 & 49.94 & \textbf{82.37} & 69.40 & 50.07 & \textbf{89.39} & 73.85 \\
\addlinespace[3pt]\cmidrule(lr){1-10}\addlinespace[1pt]
MAE-B & 49.98 & \textbf{93.05} & 75.32 & 50.06 & \textbf{96.44} & 76.79 & 49.97 & \textbf{93.10} & 75.16 \\
MAE-L & 49.93 & \textbf{94.89} & 81.13 & 50.00 & \textbf{94.00} & 76.79 & 49.96 & \textbf{93.96} & 75.62 \\
MAE-H & 49.92 & \textbf{93.12} & 81.33 & 50.09 & \textbf{96.22} & 77.13 & 49.92 & \textbf{94.33} & 76.98 \\
\addlinespace[3pt]\cmidrule(lr){1-10}\addlinespace[1pt]
DINOv2-B & 50.10 & \textbf{89.46} & 81.09 & 50.04 & \textbf{95.75} & 74.64 & 49.95 & \textbf{90.80} & 72.66 \\
DINOv2-L & 50.00 & \textbf{89.77} & 84.36 & 49.90 & \textbf{95.05} & 72.77 & 49.97 & \textbf{91.75} & 74.58 \\
\addlinespace[3pt]\cmidrule(lr){1-10}\addlinespace[1pt]
I-JEPA-H & 49.79 & \textbf{92.22} & 86.08 & 50.14 & \textbf{85.60} & 71.68 & 50.15 & \textbf{93.66} & 74.41 \\
\addlinespace[3pt]\cmidrule(lr){1-10}\addlinespace[1pt]
CLIP-B & 49.96 & \textbf{86.57} & 69.38 & 50.15 & \textbf{88.97} & 68.79 & 49.98 & \textbf{88.01} & 70.48 \\
CLIP-L & 49.99 & \textbf{86.33} & 81.21 & 49.99 & \textbf{85.58} & 68.13 & 50.02 & \textbf{91.00} & 71.88 \\
CLIP-H & 50.05 & \textbf{88.90} & 75.66 & 50.24 & \textbf{87.13} & 70.98 & 50.04 & \textbf{92.60} & 73.73 \\
\addlinespace[3pt]\cmidrule(lr){1-10}\addlinespace[1pt]
SigLIP 2-B & 49.72 & \textbf{80.95} & 72.84 & 49.94 & \textbf{89.09} & 77.30 & 49.90 & \textbf{94.19} & 70.15 \\
SigLIP 2-L & 50.14 & \textbf{86.55} & 77.44 & 50.01 & \textbf{93.32} & 71.71 & 50.12 & \textbf{93.52} & 72.61 \\
\midrule
Mean & 49.95 & \textbf{89.66} & 78.97 & 50.05 & \textbf{90.60} & 72.51 & 50.00 & \textbf{91.98} & 73.40 \\
\bottomrule
\end{tabular}
\end{table*}

\begin{table*}[tp]
\centering\small
\setlength{\tabcolsep}{5pt}
\renewcommand{\arraystretch}{1.12}
\caption{\textbf{PASCAL VOC boundary error by model, axis, and method.} Entries are normalized mean squared errors for boundary tracking on held-out images (lower is better). Bold marks the lower error for each model and axis. The final row averages equally across backbones.}
\label{tab:supp:voc-results}
\begin{tabular}{@{}l@{\hspace{12pt}}rr@{\hspace{12pt}}rr@{}}
\toprule
 & \multicolumn{2}{c}{Left--right} & \multicolumn{2}{c}{Above--below} \\
\cmidrule(lr){2-3}\cmidrule(l){4-5}
Model & ELPO plane & SVD & ELPO plane & SVD \\
\midrule
ViT-B & \textbf{0.005} & 1.937 & \textbf{0.140} & 1.486 \\
ViT-L & \textbf{0.090} & 1.019 & \textbf{0.205} & 1.577 \\
ViT-H & \textbf{0.171} & 1.799 & \textbf{0.721} & 1.795 \\
\addlinespace[3pt]\cmidrule(lr){1-5}\addlinespace[1pt]
MAE-B & \textbf{0.062} & 1.771 & \textbf{0.044} & 1.906 \\
MAE-L & \textbf{0.070} & 1.437 & \textbf{0.099} & 1.047 \\
MAE-H & \textbf{0.005} & 1.228 & \textbf{0.044} & 1.141 \\
\addlinespace[3pt]\cmidrule(lr){1-5}\addlinespace[1pt]
DINOv2-B & \textbf{0.115} & 1.389 & \textbf{0.067} & 0.802 \\
DINOv2-L & \textbf{0.089} & 1.368 & \textbf{0.419} & 2.298 \\
\addlinespace[3pt]\cmidrule(lr){1-5}\addlinespace[1pt]
I-JEPA-H & \textbf{0.581} & 1.888 & \textbf{0.046} & 1.341 \\
\addlinespace[3pt]\cmidrule(lr){1-5}\addlinespace[1pt]
CLIP-B & \textbf{0.033} & 2.104 & \textbf{0.081} & 1.840 \\
CLIP-L & \textbf{0.113} & 1.835 & \textbf{0.027} & 0.713 \\
CLIP-H & \textbf{0.035} & 0.416 & \textbf{0.115} & 2.462 \\
\addlinespace[3pt]\cmidrule(lr){1-5}\addlinespace[1pt]
SigLIP 2-B & \textbf{0.420} & 2.708 & \textbf{0.057} & 0.792 \\
SigLIP 2-L & \textbf{0.023} & 1.604 & \textbf{0.095} & 2.106 \\
\midrule
Mean & \textbf{0.129} & 1.607 & \textbf{0.154} & 1.522 \\
\bottomrule
\end{tabular}
\end{table*}

\vspace{-0.3cm}
\section{Concept Attribution}
\label{sec:supp:concepts}

To identify the visual content associated with an operation in \cref{sec:experiments:concepts}, we measure how strongly each
token participates in its subspace. This section details the construction of natural-language descriptors of individual operation subspaces, their combination into attention-head topics, and the judgments used to evaluate those topics. The same attribution pipeline is applied to \method and SVD.
\vspace{-0.2cm}
\subsection{Operation Descriptors and Image Ranking}
\label{sec:supp:concepts:attribution}

We collect the tokens entering each attention layer and normalize each to unit length. For a line or plane operation, a token's participation is the squared norm of its projection onto the operation's subspace. For an SVD mode, it is the mean of the squared projections onto the query and key singular vectors. The image score is the mean participation across all its tokens, including any prefix tokens. We rank images from CC12M~\cite{changpinyo2021cc12m} independently for each operation or mode and retain the \(100\) highest-scoring images.

\begin{figure*}[tp]

\begin{center}
\includegraphics[width=\linewidth,height=.78\textheight,keepaspectratio]{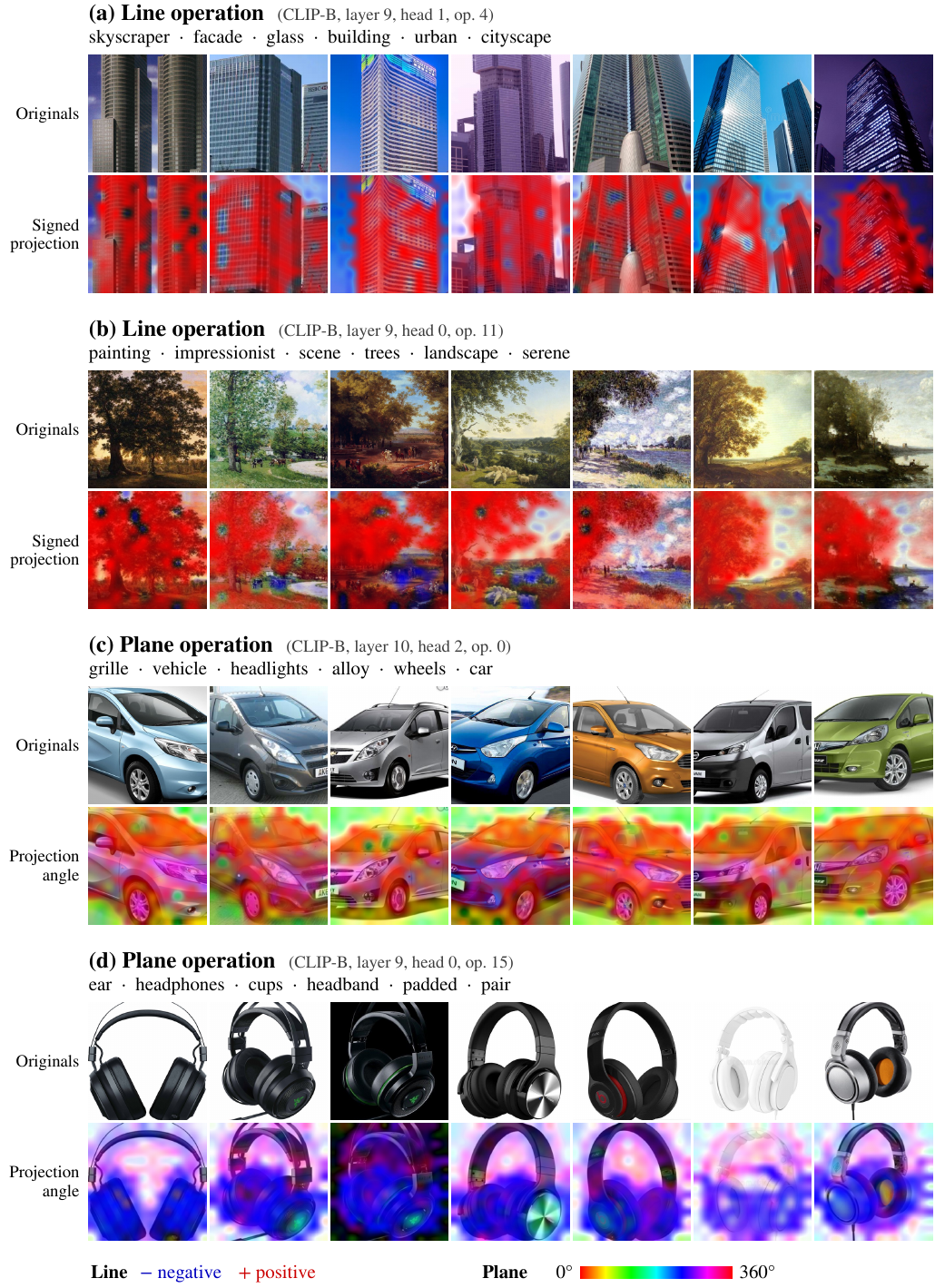}
\captionsetup{hypcap=false}
\caption{\textbf{Qualitative examples of line and plane operations in CLIP-B.}
Each panel lists the six highest-weight TF--IDF terms from the operation's natural-language descriptor in descending order and pairs seven image crops with their token projection maps.
For lines, red indicates positive projections and blue indicates negative projections.
For planes, hue gives the projection angle.}
\label{fig:supp:qualitative}
\end{center}
\end{figure*}

We use the available CaptionEmporium captions~\cite{captionemporium2024conceptual} for the selected images. We fit a shared unigram vocabulary on the caption corpus with lowercasing, Unicode accent stripping, English stop-word removal, and a minimum document frequency of \(50\). The TF--IDF vectors~\cite{salton1988term} use binary term frequencies and smoothed inverse document frequencies, with no per-caption normalization. We average the caption vectors for each operation to obtain its descriptor.
\Cref{fig:supp:qualitative} illustrates line and plane operations in CLIP-B through their natural-language descriptors, example images, and token projection maps.

\subsection{Head Topic Extraction and Evaluation}
\label{sec:supp:concepts:topics}
To summarize a head, we combine its operation descriptors while accounting for both their spectral weights and their participation on the image distribution. For a fixed attention head, let \(\vect{x}_i\) be the \(\ell_2\)-normalized TF--IDF descriptor row for operation \(i\). We extract \(K=16\) topics with weighted nonnegative matrix factorization~\cite{lee1999learning},
\begin{equation}
  (\matr{W}^{\star},\matr{H}^{\star})
  \in \operatorname*{arg\,min}_{\matr{W},\matr{H}\geq 0}
  \sum_i |c_i|\,\mathbb{E}_{t\sim\mathcal{D}}[s_i(t)]
  \bigl\|\vect{x}_i-\matr{W}_{i,:}\matr{H}\bigr\|_2^2 .
\label{eq:supp:weighted-nmf}
\end{equation}
The coefficient \(c_i\) is the corresponding line weight \(\lambda\), plane weight \(\mu\), or singular value \(\sigma\). Its magnitude captures spectral relevance. The expectation measures average participation, where \(s_i(t)\) is the participation score for token \(t\) and \(\mathcal{D}\) is the distribution over CC12M tokens. Each row of \(\matr{H}^\star\) defines a topic over the vocabulary, and each row of \(\matr{W}^\star\) gives the topic weights for an operation.

We fit the objective using NMF after rescaling the descriptor rows by the square roots of their weights. We use coordinate descent with NNDSVDa initialization, random state \(0\), a tolerance of \(10^{-4}\), and at most \(2{,}000\) iterations. For each nonzero topic, we keep the shortest prefix of its highest-weight terms whose cumulative squared coefficients reach \(80\%\) of the topic's squared norm. We give this list to GPT-6 Luna~\cite{openai2026gpt6luna} using the system prompt below.

\begin{figure*}[p]
\label{sec:supp:concepts:judge}
\begin{tcolorbox}[
  colback=white,
  colframe=black!45,
  colbacktitle=black!5,
  coltitle=black,
  fonttitle=\bfseries,
  title={Head Topic Evaluation Prompt},
  title after break={Head Topic Evaluation Prompt (continued)},
  boxrule=.45pt,
  arc=0pt,
  left=5pt,
  right=5pt,
  top=3pt,
  bottom=3pt
]
\small
\input{sec/supp/head-topic-prompt}
\end{tcolorbox}
\end{figure*}

 \begin{samepage}
The judge separately records whether the terms express a dominant theme and whether they predominantly describe low-level visual appearance. For each layer, we pool the judged topics across heads before computing
percentages.\par
\end{samepage}

\subsection{Low-Level Head Topics by Model Family}
\label{sec:supp:concepts:low-level}

\begin{figure*}[tp]
\begin{center}
  \centering
  \includegraphics[width=\linewidth]{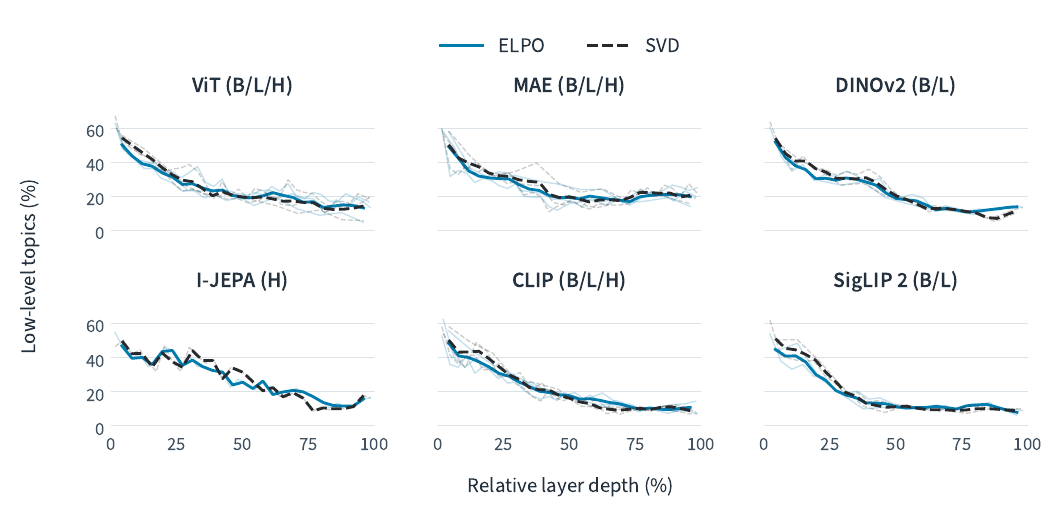}
  \captionsetup{hypcap=false}
  \caption{\textbf{Percentage of low-level head topics by model family and relative layer depth.}
  Faint lines show individual models at their observed layer depths. Thick lines show the family means.
  Each rate is the percentage of judged topics labeled predominantly low-level within a layer.}
  \label{fig:supp:low-level-topics}
\end{center}
\end{figure*}

\Cref{fig:supp:low-level-topics} shows that, for both decompositions, low-level topics are more frequent in the earlier layers of the networks across all families. The decline need not be monotonic:
MAE shows a late plateau, while I-JEPA has local reversals. This profile
complements the coherence results in the main paper by showing
how the visual content summarized by the topics changes with depth.

\subsection{Head Topic Results by Model}
\label{sec:supp:concepts:results}

\Cref{tab:supp:head-topic-results} reports
dominant-theme rates and low-level prevalence in separate column groups. For each
measure, we first pool judged topics across heads within each layer,
then average the layer percentages with equal weight. 

\method has a higher dominant-theme rate in all \SuppTopicDominantWins{}
model averages, with an overall rate of \SuppTopicDominantElpo\% compared
with \SuppTopicDominantSvd\% for SVD, consistent with the main paper.

\suppressfloats[t]
\begin{table}[t]
\centering\small
\setlength{\tabcolsep}{4pt}
\renewcommand{\arraystretch}{1.12}
\caption{\textbf{Head-topic judgments by model and decomposition.} Percentages report the dominant-theme and low-level appearance judgments, averaged with equal weight across a model's layers. Bold compares ELPO and SVD for dominant-theme coherence; low-level prevalence is descriptive. The final row averages equally across backbones.}
\label{tab:supp:head-topic-results}
\begin{tabular}{@{}l@{\hspace{12pt}}rr@{\hspace{12pt}}rr@{}}
\toprule
 & \multicolumn{2}{c}{Dominant theme} & \multicolumn{2}{c}{Low-level} \\
\cmidrule(lr){2-3}\cmidrule(lr){4-5}
Model & ELPO & SVD & ELPO & SVD \\
\midrule
ViT-B & \textbf{70.0} & 61.1 & 21.7 & 22.8 \\
ViT-L & \textbf{58.9} & 51.7 & 24.5 & 24.5 \\
ViT-H & \textbf{53.1} & 45.8 & 28.0 & 28.4 \\
\addlinespace[3pt]\cmidrule(lr){1-5}\addlinespace[1pt]
MAE-B & \textbf{66.2} & 58.7 & 27.3 & 29.8 \\
MAE-L & \textbf{68.4} & 60.2 & 25.0 & 25.5 \\
MAE-H & \textbf{68.8} & 60.6 & 23.6 & 24.4 \\
\addlinespace[3pt]\cmidrule(lr){1-5}\addlinespace[1pt]
DINOv2-B & \textbf{70.3} & 63.9 & 22.4 & 22.7 \\
DINOv2-L & \textbf{67.3} & 62.7 & 24.6 & 25.3 \\
\addlinespace[3pt]\cmidrule(lr){1-5}\addlinespace[1pt]
I-JEPA-H & \textbf{59.1} & 52.3 & 27.6 & 27.8 \\
\addlinespace[3pt]\cmidrule(lr){1-5}\addlinespace[1pt]
CLIP-B & \textbf{72.4} & 67.8 & 23.4 & 24.0 \\
CLIP-L & \textbf{72.2} & 66.1 & 22.2 & 21.6 \\
CLIP-H & \textbf{71.2} & 65.3 & 19.8 & 20.4 \\
\addlinespace[3pt]\cmidrule(lr){1-5}\addlinespace[1pt]
SigLIP 2-B & \textbf{75.4} & 67.4 & 18.4 & 20.2 \\
SigLIP 2-L & \textbf{71.9} & 65.6 & 18.9 & 19.4 \\
\midrule
Mean & \textbf{67.5} & 60.7 & 23.4 & 24.0 \\
\bottomrule
\end{tabular}
\end{table}

\section{Parameter-Efficient Adaptation}
\label{sec:supp:adaptation}

The adaptation experiment asks whether the subspaces exposed by \method
also provide useful directions for changing a model's behavior. We learn
one scalar per selected operation while keeping the pretrained backbone
and its downstream classifier fixed. We first describe the common training
protocol and parameter budgets, then explain how the learned edits can be
absorbed into the original attention projections.

\subsection{Experimental Protocol and Parameter Budgets}
\label{sec:supp:adaptation:protocol}

We use the train, validation, and test splits provided for DTD~\cite{cimpoi2014describing}, FGVC Aircraft~\cite{maji2013aircraft}, and Flowers102~\cite{nilsback2008flowers}. For DTD we use partition \(1\), and for FGVC Aircraft we predict the aircraft variant. We use bicubic resizing and center cropping to process all images at \(\SuppImageHeight\times\SuppImageWidth\). We first extract frozen backbone features and train a linear classification head. We then freeze the classification head and optimize only the parameters of the attention adaptation with the model in evaluation mode.

We set the training random seed to \(7\). Both stages use cross-entropy, AdamW with learning rate \(10^{-3}\), and batch size \(64\). The classifier uses weight decay \(10^{-2}\), and the adaptation parameters use zero weight decay. Each stage runs for up to \(300\) epochs with early stopping after \(5\) epochs without a strict improvement in validation accuracy. We restore the checkpoint with highest validation accuracy and evaluate the selected model on the test split.

\paragraph{Comparable parameter budgets.}
For a network with \(L\) layers, \(H\) heads per layer, and head dimension \(d_h\), we express budgets in units of \(b=LHd_h\). \method learns one scalar per selected operation in each layer, with a budget of \(b\) for planes, \(2b\) for lines, and \(3b\) for both in the evaluated models. The diagonal SVFT baseline~\cite{lingam2024svft} tunes singular values of the query projection (\(b\)) or of both the query and key projections (\(2b\)), holding the singular vectors fixed. Rank-one LoRA~\cite{hu2022lora} learns two vectors per edited projection, giving budgets of \(2b\) for the query and \(4b\) for the query and key together. These budgets count only the trainable adaptation parameters. The direct
comparisons are therefore planes against query-only SVFT at \(b\), and
lines against query-and-key SVFT and query-only LoRA at \(2b\). Adapting
both operation types uses \(3b\), between the two LoRA configurations.

\subsection{Subspace Edits and Folding into QKV Projections}
\label{sec:supp:adaptation:folding}

The learned scalars act on token components within each operation's subspace. For operation \(j\), let the columns of \(\matr{U}_j\) form an orthonormal basis for its line or plane, and let \(\proj_j=\matr{U}_j\matr{U}_j^\top\) be the corresponding orthogonal projector. The edit adds a learned multiple of each projected component to the attention input token \(\vect{x}\),
\begin{equation}
  \widetilde{\vect{x}}=\matr{T}\vect{x},
  \qquad
  \matr{T}=\matr{I}+\sum_{j\in\mathcal{J}}\gamma_j\proj_j .
\label{eq:supp:subspace-edit}
\end{equation}
We initialize all \(\gamma_j\) to zero, so the edit starts as the identity. For an edit to a single subspace \(j\), the projected token is
\(\proj_j\widetilde{\vect{x}}=(1+\gamma_j)\proj_j\vect{x}\).
Thus \(|1+\gamma_j|\) scales the projection norm, and setting \(\gamma_j=-1\) ablates the projected component. When the selected subspaces are nonorthogonal, an edit to one subspace can also change the token's projection onto another.

\begin{samepage}
Because the edit is applied before attention, the layer's three input projections all act on \(\widetilde{\vect{x}}\). After training, we can fold the transform into their weights,
\begin{equation}
  \WQ'=\WQ\matr{T},\qquad
  \WK'=\WK\matr{T},\qquad
  \matr{W}_{V}'=\matr{W}_{V}\matr{T}.
\label{eq:supp:folding}
\end{equation}
 
\end{samepage}

\subsection{Adaptation Results by Model}
\label{sec:supp:adaptation:results}

\Cref{tab:supp:tuning-dtd,tab:supp:tuning-aircraft,tab:supp:tuning-flowers} report validation-selected test accuracy for every
model, dataset, and adaptation method. Columns are grouped by parameter
budget so that matched comparisons can be read together; the base budget
\(b\) is given explicitly for each model.

\begin{table*}[tp]
\centering\small
\setlength{\tabcolsep}{5pt}
\renewcommand{\arraystretch}{1.00}
\caption{\textbf{DTD adaptation results by model and method.} Validation-selected test accuracy (\%). Budgets are multiples of $b=LHd_h$ (layers times model width). Q and QK denote adaptation of the query projection alone and of the query and key projections, respectively. Bold marks the highest accuracy at each shared budget within a model. The final row averages equally across backbones; the $3b$ and $4b$ columns have different budgets and are not bolded.}
\label{tab:supp:tuning-dtd}
\begin{tabular}{@{}lr@{\hspace{9pt}}rr@{\hspace{9pt}}rrr@{\hspace{9pt}}r@{\hspace{9pt}}r@{}}
\toprule
 &  & \multicolumn{2}{c}{$b$} & \multicolumn{3}{c}{$2b$} & \multicolumn{1}{c}{$3b$} & \multicolumn{1}{c}{$4b$} \\
\cmidrule(lr){3-4}\cmidrule(lr){5-7}\cmidrule(lr){8-8}\cmidrule(l){9-9}
Model & Base $b$ & ELPO & SVFT & ELPO & SVFT & LoRA & ELPO & LoRA \\
 &  & Planes & Q & Lines & QK & Q & Both & QK \\
\midrule
ViT-B & 9,216 & \textbf{74.57} & 71.91 & \textbf{74.79} & 72.23 & 72.98 & 75.05 & 73.19 \\
ViT-L & 24,576 & \textbf{74.68} & 72.77 & 74.89 & 72.55 & \textbf{75.27} & 75.21 & 75.43 \\
ViT-H & 40,960 & \textbf{74.04} & 72.55 & \textbf{74.20} & 72.50 & 73.24 & 74.52 & 73.30 \\
\addlinespace[3pt]\cmidrule(lr){1-9}\addlinespace[1pt]
MAE-B & 9,216 & \textbf{65.90} & 63.99 & \textbf{66.60} & 64.63 & 64.52 & 66.38 & 64.47 \\
MAE-L & 24,576 & 69.20 & \textbf{69.41} & \textbf{70.27} & 70.21 & 69.10 & 69.89 & 69.47 \\
MAE-H & 40,960 & \textbf{71.44} & 70.74 & \textbf{72.45} & 71.22 & 70.05 & 71.54 & 72.18 \\
\addlinespace[3pt]\cmidrule(lr){1-9}\addlinespace[1pt]
DINOv2-B & 9,216 & \textbf{81.60} & 80.96 & \textbf{81.38} & 80.53 & 80.64 & 81.38 & 81.97 \\
DINOv2-L & 24,576 & \textbf{82.13} & 81.70 & 81.76 & 81.86 & \textbf{82.39} & 83.03 & 82.55 \\
\addlinespace[3pt]\cmidrule(lr){1-9}\addlinespace[1pt]
I-JEPA-H & 40,960 & 65.90 & \textbf{65.96} & 66.17 & 66.33 & \textbf{67.29} & 66.81 & 67.07 \\
\addlinespace[3pt]\cmidrule(lr){1-9}\addlinespace[1pt]
CLIP-B & 9,216 & 81.44 & \textbf{81.81} & 81.44 & 82.02 & \textbf{82.18} & 82.29 & 82.18 \\
CLIP-L & 24,576 & \textbf{84.79} & 84.47 & 84.36 & 84.57 & \textbf{84.95} & 84.79 & 85.05 \\
CLIP-H & 40,960 & \textbf{84.41} & 83.88 & 85.16 & 84.63 & \textbf{85.43} & 85.27 & 85.59 \\
\addlinespace[3pt]\cmidrule(lr){1-9}\addlinespace[1pt]
SigLIP 2-B & 9,216 & 82.82 & \textbf{83.09} & \textbf{83.19} & 82.61 & 82.77 & 83.30 & 83.09 \\
SigLIP 2-L & 24,576 & \textbf{84.68} & 84.36 & \textbf{84.57} & 84.10 & 84.26 & 84.52 & 84.47 \\
\midrule
Mean & --- & \textbf{76.97} & 76.26 & \textbf{77.23} & 76.43 & 76.79 & 77.43 & 77.14 \\
\bottomrule
\end{tabular}
\end{table*}

\begin{table*}[tp]
\centering\small
\setlength{\tabcolsep}{5pt}
\renewcommand{\arraystretch}{1.00}
\caption{\textbf{FGVC Aircraft adaptation results by model and method.} Validation-selected test accuracy (\%). Budgets are multiples of $b=LHd_h$ (layers times model width). Q and QK denote adaptation of the query projection alone and of the query and key projections, respectively. Bold marks the highest accuracy at each shared budget within a model. The final row averages equally across backbones; the $3b$ and $4b$ columns have different budgets and are not bolded.}
\label{tab:supp:tuning-aircraft}
\begin{tabular}{@{}lr@{\hspace{9pt}}rr@{\hspace{9pt}}rrr@{\hspace{9pt}}r@{\hspace{9pt}}r@{}}
\toprule
 &  & \multicolumn{2}{c}{$b$} & \multicolumn{3}{c}{$2b$} & \multicolumn{1}{c}{$3b$} & \multicolumn{1}{c}{$4b$} \\
\cmidrule(lr){3-4}\cmidrule(lr){5-7}\cmidrule(lr){8-8}\cmidrule(l){9-9}
Model & Base $b$ & ELPO & SVFT & ELPO & SVFT & LoRA & ELPO & LoRA \\
 &  & Planes & Q & Lines & QK & Q & Both & QK \\
\midrule
ViT-B & 9,216 & \textbf{38.49} & 34.95 & \textbf{40.02} & 35.13 & 38.94 & 40.14 & 40.05 \\
ViT-L & 24,576 & \textbf{49.23} & 42.21 & 49.17 & 45.30 & \textbf{49.38} & 51.49 & 52.36 \\
ViT-H & 40,960 & \textbf{49.86} & 46.05 & \textbf{50.26} & 46.23 & 48.72 & 50.47 & 50.20 \\
\addlinespace[3pt]\cmidrule(lr){1-9}\addlinespace[1pt]
MAE-B & 9,216 & \textbf{34.44} & 30.00 & \textbf{35.79} & 28.89 & 31.41 & 35.88 & 34.50 \\
MAE-L & 24,576 & 45.63 & \textbf{46.44} & 47.37 & 48.48 & \textbf{49.44} & 49.14 & 52.45 \\
MAE-H & 40,960 & \textbf{54.43} & 53.65 & 55.51 & 57.25 & \textbf{58.00} & 56.41 & 60.58 \\
\addlinespace[3pt]\cmidrule(lr){1-9}\addlinespace[1pt]
DINOv2-B & 9,216 & \textbf{72.73} & 72.34 & \textbf{72.82} & 72.64 & 72.19 & 73.24 & 72.31 \\
DINOv2-L & 24,576 & \textbf{76.06} & 74.26 & 76.03 & 76.06 & \textbf{77.08} & 77.20 & 78.07 \\
\addlinespace[3pt]\cmidrule(lr){1-9}\addlinespace[1pt]
I-JEPA-H & 40,960 & \textbf{42.93} & 40.62 & \textbf{45.39} & 43.50 & 44.82 & 46.05 & 48.21 \\
\addlinespace[3pt]\cmidrule(lr){1-9}\addlinespace[1pt]
CLIP-B & 9,216 & 59.35 & \textbf{59.44} & 60.31 & 59.32 & \textbf{60.43} & 59.95 & 59.98 \\
CLIP-L & 24,576 & \textbf{67.90} & 66.94 & 68.02 & 67.06 & \textbf{68.98} & 68.20 & 69.58 \\
CLIP-H & 40,960 & \textbf{73.96} & 72.49 & 74.20 & 72.85 & \textbf{74.62} & 73.60 & 75.46 \\
\addlinespace[3pt]\cmidrule(lr){1-9}\addlinespace[1pt]
SigLIP 2-B & 9,216 & 68.08 & \textbf{68.17} & \textbf{67.99} & 67.93 & 67.87 & 69.04 & 68.41 \\
SigLIP 2-L & 24,576 & \textbf{77.05} & 75.82 & 77.14 & 76.75 & \textbf{77.44} & 78.04 & 77.62 \\
\midrule
Mean & --- & \textbf{57.87} & 55.96 & \textbf{58.57} & 56.96 & 58.52 & 59.20 & 59.98 \\
\bottomrule
\end{tabular}
\end{table*}

\begin{table*}[tp]
\centering\small
\setlength{\tabcolsep}{5pt}
\renewcommand{\arraystretch}{1.00}
\caption{\textbf{Flowers102 adaptation results by model and method.} Validation-selected test accuracy (\%). Budgets are multiples of $b=LHd_h$ (layers times model width). Q and QK denote adaptation of the query projection alone and of the query and key projections, respectively. Bold marks the highest accuracy at each shared budget within a model. The final row averages equally across backbones; the $3b$ and $4b$ columns have different budgets and are not bolded.}
\label{tab:supp:tuning-flowers}
\begin{tabular}{@{}lr@{\hspace{9pt}}rr@{\hspace{9pt}}rrr@{\hspace{9pt}}r@{\hspace{9pt}}r@{}}
\toprule
 &  & \multicolumn{2}{c}{$b$} & \multicolumn{3}{c}{$2b$} & \multicolumn{1}{c}{$3b$} & \multicolumn{1}{c}{$4b$} \\
\cmidrule(lr){3-4}\cmidrule(lr){5-7}\cmidrule(lr){8-8}\cmidrule(l){9-9}
Model & Base $b$ & ELPO & SVFT & ELPO & SVFT & LoRA & ELPO & LoRA \\
 &  & Planes & Q & Lines & QK & Q & Both & QK \\
\midrule
ViT-B & 9,216 & \textbf{98.60} & \textbf{98.60} & \textbf{98.60} & \textbf{98.60} & \textbf{98.60} & 98.60 & 98.60 \\
ViT-L & 24,576 & \textbf{99.02} & \textbf{99.02} & \textbf{99.02} & \textbf{99.02} & \textbf{99.02} & 99.02 & 99.02 \\
ViT-H & 40,960 & \textbf{98.73} & 98.46 & \textbf{98.73} & 98.46 & 98.70 & 98.80 & 98.70 \\
\addlinespace[3pt]\cmidrule(lr){1-9}\addlinespace[1pt]
MAE-B & 9,216 & \textbf{71.43} & 63.91 & \textbf{71.28} & 63.99 & 70.19 & 71.95 & 70.48 \\
MAE-L & 24,576 & \textbf{77.64} & 72.19 & \textbf{78.09} & 72.24 & 77.12 & 78.16 & 78.94 \\
MAE-H & 40,960 & \textbf{76.22} & 67.98 & 77.18 & 67.98 & \textbf{77.75} & 77.82 & 79.61 \\
\addlinespace[3pt]\cmidrule(lr){1-9}\addlinespace[1pt]
DINOv2-B & 9,216 & \textbf{99.66} & \textbf{99.66} & \textbf{99.66} & 99.64 & \textbf{99.66} & 99.66 & 99.66 \\
DINOv2-L & 24,576 & \textbf{99.67} & \textbf{99.67} & \textbf{99.67} & \textbf{99.67} & \textbf{99.67} & 99.67 & 99.67 \\
\addlinespace[3pt]\cmidrule(lr){1-9}\addlinespace[1pt]
I-JEPA-H & 40,960 & \textbf{96.89} & 96.65 & 97.06 & 96.96 & \textbf{97.41} & 97.19 & 97.41 \\
\addlinespace[3pt]\cmidrule(lr){1-9}\addlinespace[1pt]
CLIP-B & 9,216 & \textbf{96.88} & \textbf{96.88} & 96.75 & 96.93 & \textbf{96.99} & 97.01 & 96.85 \\
CLIP-L & 24,576 & \textbf{98.44} & \textbf{98.44} & \textbf{98.44} & \textbf{98.44} & \textbf{98.44} & 98.44 & 98.44 \\
CLIP-H & 40,960 & \textbf{98.96} & 98.62 & 98.98 & 98.89 & \textbf{99.07} & 98.98 & 99.17 \\
\addlinespace[3pt]\cmidrule(lr){1-9}\addlinespace[1pt]
SigLIP 2-B & 9,216 & \textbf{99.04} & 98.96 & \textbf{99.04} & 99.02 & \textbf{99.04} & 99.04 & 99.04 \\
SigLIP 2-L & 24,576 & \textbf{99.35} & 99.32 & \textbf{99.37} & \textbf{99.37} & 99.35 & 99.35 & 99.33 \\
\midrule
Mean & --- & \textbf{93.61} & 92.03 & \textbf{93.71} & 92.09 & 93.64 & 93.83 & 93.92 \\
\bottomrule
\end{tabular}
\end{table*}

\end{document}